%% file: main.tex
\pdfoutput=1 %
\documentclass[11pt, logo, nomathcommands]{ydulab}

\input{macro}

\logofile{assets/embodied_minds_lab_logo}

\title{Scaling Inverse Design with Graph Energy Minimization}

\author[1]{Yu Yao}
\author[2]{Yilun Du}

\affil[1]{MIT}
\affil[2]{Harvard}

\organization{Embodied Minds Lab}
\correspondingauthor{Correspondence to yu\_yao@mit.edu, ydu@seas.harvard.edu}

\begin{abstract}
\input{sections/abstract}
\end{abstract}

\begin{document}

\maketitle
\vspace{-10pt}
\begin{figure*}[!h]
\centering
\includegraphics[width=\linewidth]{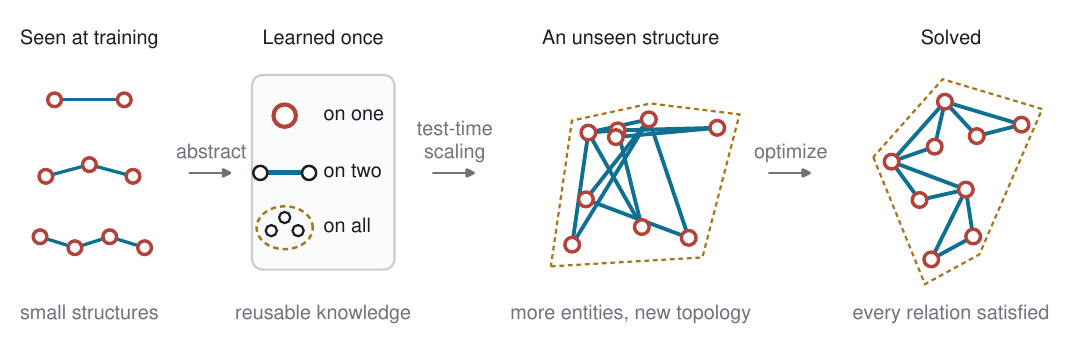}
\caption{\textbf{GEM: learn reusable concepts during training, solve new problems at inference.}}
\label{fig:concept}
\end{figure*}
\vspace{-20pt}
\input{sections/introduction}

\input{sections/method}

\input{sections/experiments}

\input{sections/related_work}

\input{sections/conclusion}

\input{sections/misc}

\bibliographystyle{abbrvnat}
\bibliography{references}

\clearpage
\appendix
\input{sections/appendix/appendix}

\end{document}

%% file: macro.tex
\usepackage{xurl} %
\usepackage{fontawesome5} %
\usepackage{tikz}
\usetikzlibrary{positioning, decorations.pathmorphing}
\tikzset{snake it/.style={decorate, decoration=snake}}
\definecolor{spblue}{HTML}{00b5ea}
\definecolor{spred}{HTML}{E74C3C}
\definecolor{spgreen}{HTML}{2ECC71}
\definecolor{lightpink}{rgb}{0.98, 0.88, 0.95}
\definecolor{softblue}{RGB}{38, 139, 210}
\definecolor{softgreen}{RGB}{0, 153, 0}
\definecolor{lightblue}{RGB}{173,216,230}
\definecolor{superlightred}{RGB}{255,204,203}

\input{math_commands.tex}

%% file: math_commands.tex
\usepackage{amsmath,amsfonts,bm}

\def\eqref#1{equation~\ref{#1}}

\def\1{\bm{1}}

\DeclareMathAlphabet{\mathsfit}{\encodingdefault}{\sfdefault}{m}{sl}
\SetMathAlphabet{\mathsfit}{bold}{\encodingdefault}{\sfdefault}{bx}{n}
\newcommand{\tens}[1]{\bm{\mathsfit{#1}}}

\def\gC{{\mathcal{C}}}

\def\gN{{\mathcal{N}}}

\def\gR{{\mathcal{R}}}

\newcommand{\etens}[1]{\mathsfit{#1}}

\DeclareMathOperator*{\argmin}{arg\,min}

%% file: sections/abstract.tex
{\vspace{-20pt}
\ttfamily\href{https://github.com/AI4SciDisc/Graph_Energy_Minimization}{\textcolor{black}{\faGithub}\ \footnotesize\textcolor{magenta}{Embodied-Minds-Lab/Graph-Energy-Minimization}}}\\[0.6em]
Inverse design, where input variables are optimized to achieve a desired objective, is a fundamental problem across science and engineering. Modern approaches increasingly rely on learned surrogate models to enable efficient optimization, yet their performance can degrade when optimization drives candidate designs beyond the training distribution, particularly as the size and complexity of the design problem increase. We introduce Graph Energy Minimization (GEM), a framework for generalizable inverse design based on learning reusable energy representations rather than a monolithic forward mapping from problem instances to solutions. During training, GEM learns energy functions representing reusable relations from smaller, tractable structures. At inference time, these learned relations are composed according to the structure of a new problem, constructing an energy landscape over problems that contain more entities and unseen topology without retraining. New design objectives can be incorporated directly into this landscape, and solutions are obtained by minimizing the composed energy landscape. This formulation turns generalization from extrapolating a learned surrogate to recomposing learned knowledge over new structures. Through extensive experiments with out-of-distribution topology, scale, and constitution,  we demonstrate the efficacy of GEM across various structural generalization scenarios.

%% file: sections/introduction.tex
\section{Introduction}
\label{sec:intro}

Inverse design, which seeks design variables that optimize desired objectives
subject to the constraints of an underlying system, is a fundamental problem
across science and engineering.
It arises in applications ranging from jet-engine design
\citep{athanasopoulos2009parametric} and nanophotonics
\citep{molesky2018inverse} to robotic shape optimization
\citep{saghafi2020optimal} and battery design
\citep{bhowmik2019perspective}.
Such problems are challenging because evaluating a candidate design often
requires reasoning through complex interacting dynamics, the design space can
be high dimensional, and the desired system at test time may differ
substantially from that encountered during training, which intrinsically requires the ability to generalize to novel conditions and distributions. 

Recent learning-based approaches have made substantial progress by replacing
expensive physical simulators with learned forward surrogates~\citep{allen2022inverse, jing2022neural, lu2021physics, pourkamali2024twostage}. In this paradigm, models are exposed to a large number of solutions and learn statistical heuristics to map problem instances to solutions in an end-to-end fashion~\citep{allen2022inverse}, which dramatically reduces the cost of repeatedly invoking a forward simulator and
has established learned models as a promising tool for inverse design. While this standard paradigm allows models to learn useful heuristics from data, it suffers from limited generalization beyond the training distribution and makes inference-time optimization vulnerable to adversarial modes~\citep{qzhao2022graphpde}. A root cause of this learning fashion is that the forward model does not have a measure of data likelihood and does not know which design parameters are in or out of the training distribution. %

Human beings reason in a different way, where they first learn the rules and constraints
governing a problem, and then apply them in a compositional
manner to arrive at a solution. 
Within this learning fashion, humans are able to solve new problems without observing
their solutions before.
Moreover, when prompted with harder tasks, humans 
would invest more time, searching for a solution, rather than relying on heuristics~\citep{ackerman2017meta, kahneman2011thinking}. This perspective also motivates what models should represent so that inference-time reasoning can solve novel problems.

\begin{figure}[h]
\centering
\includegraphics[width=\linewidth]{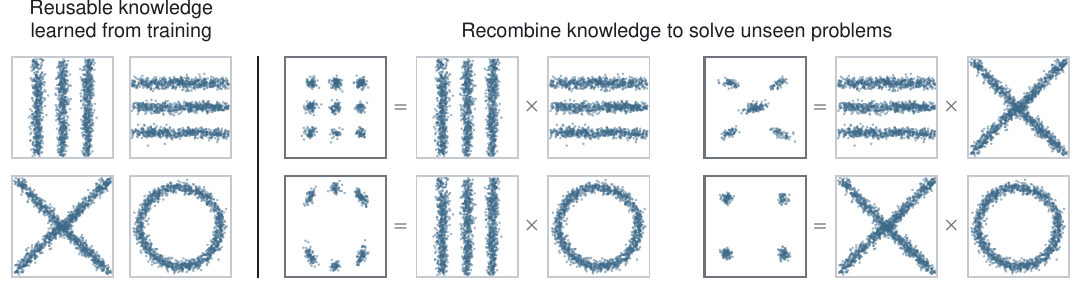}
\caption{\textbf{Learning in a compositional paradigm, instead of a monolithic forward mapping.} }
\label{fig:paradigms}
\end{figure}

Building on this principle, we introduce \textbf{Graph Energy Minimization (GEM)}, a learning framework that represents reusable knowledge as energy functions and composes them to solve novel problems at inference time. GEM represents each problem as a factor graph, where variable nodes correspond to the unknowns to be solved and factor nodes encode relations among subsets of those variables. Rather than learning a monolithic forward mapping, GEM learns a shared energy representation for each relation type in a reusable knowledge vocabulary. Given a new problem, GEM instantiates these relation energies according to its factor structure and assembles them into a global energy landscape. The solution is then obtained by minimizing this composed landscape at inference time.

This separation of reusable knowledge from problem structure enables a distinct form of test-time scaling. During training, GEM learns relation energies from relatively small and tractable structures. At inference time, the number of entities, the number of instantiated relations, and their connectivity may all change, while the learned knowledge remain unchanged. Given a structurally new problem, GEM can instantiate the corresponding energies on an unseen factor graph and construct a global energy landscape without retraining. Problem-specific objectives and constraints available only at inference time can likewise be incorporated as additional energy terms. GEM therefore solves increasingly large and structurally complex problems by allocating additional computation to minimizing the composed landscape, rather than by retraining or extrapolating a monolithic predictor.

We evaluate GEM through extensive experiments, across inverse-design problems that systematically differ in structural complexity beyond training, spanning design topology, system scale, and material constitution, and we show that GEM demonstrates superior performance regardless of backbones. 

{Our contributions are threefold.}
\textbf{(1)}, we formulate solving inverse design as a
problem of representing reusable knowledge from the data structures.
\textbf{(2)}, we introduce {Graph Energy Minimization}, which learns reusable energy representations from simple structures and composes them on unseen structures at inference time, enabling new problems and objectives to be solved through energy minimization without retraining the learned vocabulary.
\textbf{(3)}, we introduce a complex inverse design benchmark supported by a real-world physics engine, covering generalization in design topology, system scale, and material constitution and demonstrate GEM's powerful generalization.
Together, these results suggest an alternative route to scaling
inverse design: \textbf{\emph{learn reusable knowledge on simple problems, compose it into new structures, and reason over those structures at inference time}.}

%% file: sections/method.tex
\section{Preliminaries}
\label{sec:background}

\textbf{Inverse Design of Physical Systems.} Let $u(x,t;\gamma)$ be the state of a dynamical system at time $t$ and location $x$, whose dynamics is described by a partial differential equation (PDE)~\citep{brandstetter2022message}. Here $\gamma=(u_0, \mathcal{B})\in\Gamma$ consists of the initial state $u_0$ and boundary condition $\mathcal{B}$, $\Gamma$ is the design space, and we refer to $\gamma$ as the ``boundary'' for simplicity.\footnote{Since $\mathcal{B}$ is the boundary in space and the initial state $u_0$ can be seen as the ``boundary'' in time.} A specific $\gamma$ determines a trajectory $u_{[0,T]}(\gamma):=\{u(x,t;\gamma)\mid t\in[0,T]\}$, and a design objective $\mathcal{J}$ scores its quality, as a function of the trajectory $u_{[0,T]}$ and of $\gamma$ itself. Inverse design seeks the boundary $\hat{\gamma}$ that minimizes $\mathcal{J}$:
\begin{equation}
\label{eq:design_obj}
\hat{\gamma} = \argmin_{\gamma}\mathcal{J}(u_{[0,T]}(\gamma),\gamma).
\end{equation}
Thus $\mathcal{J}$ depends on $\gamma$ through two routes: $\gamma$ shapes the future trajectory that $\mathcal{J}$ evaluates, and it may also enter $\mathcal{J}$ directly through the boundary shape. In practice the ground-truth dynamics is unavailable; we observe only the discretized trajectory $U_{[0,T]}(\gamma)=(U_0, U_1, \ldots,U_T)$ at time steps $t=0,1,\ldots,T$, and only for a limited diversity of boundaries $\gamma\in\Gamma$. The dominant approach trains a neural surrogate $f_\theta$ of the forward dynamics and rolls it out autoregressively~\citep{allen2022inverse},
\begin{equation}
\label{eq:autoregressive}
\hat{U}_{t}(\gamma) = f_\theta(\hat{U}_{t-1}(\gamma), \gamma),\quad \hat{U}_0:=U_0,\ \gamma=(U_0, \mathcal{B}),
\end{equation}
where $\hat{U}_t$ is the surrogate prediction. Design then optimizes $\mathcal{J}(\hat{U}_{[0,T]}(\gamma),\gamma)$ over $\gamma$ with this rollout. Since at test time the horizon $T$, the state dimension $\mathrm{dim}(U_{[0,T]}(\gamma))$, and the complexity of $\gamma$ may all far exceed the training regime, this scheme demands substantial out-of-distribution generalization---we therefore cast inverse design as \emph{inference} in a generative model over trajectories.

\textbf{Reasoning with Implicit Energy Landscapes.}
Denoising diffusion models reverse a Markovian process that gradually corrupts a clean sample $x$ into Gaussian noise $z_S\sim\mathcal{N}(0,I)$ over $S$ steps:
\begin{equation}
q(z_{0:S})=q(z_0)\prod_{s=1}^{S} q(z_s\mid z_{s-1}), \qquad
p_\theta(z_{S:0})=p(z_S)\prod_{s=S}^{1} p_\theta(z_{s-1}\mid z_s).
\label{eq:factorize}
\end{equation}
The reverse transition is parameterized by a noise predictor $\epsilon_\theta(z_s,s,y)$, where $y$ denotes any conditioning information (in our setting the factor graph $G$):
\begin{equation}
p_\theta(z_{s-1}\mid z_s) := \mathcal{N}\bigl(\mu_\theta(z_s,s,y),\,\sigma_s^2 I\bigr),
\qquad
\mu_\theta(z_s,s,y)=z_s-\epsilon_\theta(z_s,s,y),
\label{eq:reverse_gaussian}
\end{equation}
and sampling follows a Langevin-like update
\begin{equation}
z_{s-1}=z_s-{\epsilon_\theta(z_s,s,y)}+{\sigma_s\,\xi_s},
\qquad \xi_s \sim \mathcal{N}(0,I),
\label{eqn:diffusion_langevin}
\end{equation}
trained by minimizing the denoising objective
$\mathcal{L}_{\mathrm{diff}}(\theta)=\mathbb{E}_{z_0,\,y,\,s,\,\xi}\!\left[\left\|\xi-\epsilon_\theta(z_s,s,y)\right\|_2^2\right].$
\citet{du2024reducereuserecyclecompositional, du2020compositional} demonstrated that the noise score is the gradient of an energy manifold, $\epsilon_\theta(z_s, s, y) \propto -\nabla_{z_s} \log p_\theta(z_s \mid y)$ and diffusion sampling is energy minimization. Therefore, adding denoising scores is equivalent to summing implicit energy gradients.

\textbf{Composing Energy Landscapes for Generative Design.}
Given $n$ independent EBMs with energies $E_\theta^1(x),\cdots,E_\theta^n(x)$ and densities $p_\theta^i(x)\propto e^{-E_\theta^i(x)}$, their product is again an EBM whose energy is:
\begin{equation}
    \label{eq:compose_ebm}
    p_{\mathrm{compose}}(x)
    \propto
    \prod_{i=1}^{n} p_\theta^i(x)
    \propto
    \exp\left(-\sum_{i=1}^{n}E_\theta^i(x)\right).
\end{equation}
Samples from this composed landscape are drawn by Langevin dynamics on the composed energy,
\begin{equation}
    \label{eq:langevin_condition}
    x_{s}
    =
    x_{s-1}
    -
    \frac{\eta}{2}
    \nabla_{x}
    \left(
    \sum_{i=1}^{n}E_\theta^i(x_{s-1})
    \right)
    +
    \mathcal{N}(0,\sigma_s^2 I),
\end{equation}
with step size $\eta$. For the $i$-th model, let $p_\theta^i(z_{s-1}\mid z_s)$ be its reverse transition and $\epsilon_\theta^i(z_s,s)$ its energy-gradient estimator; composition amounts to summing the gradients into a composed score $\sum_{i=1}^{n}\epsilon_\theta^i(z_s,s)$, giving the composed reverse process
\begin{equation}
    \label{eqn:diffusion_compose}
    p_{\mathrm{compose}}(z_{s-1}\mid z_s)
    =
    \mathcal{N}
    \left(
    z_s
    -
    \sum_{i=1}^{n}\epsilon_\theta^i(z_s,s),\;
    \sigma_s^2 I
    \right).
\end{equation}
This structure is the lever for generalization: a model trained on simple energy landscapes can be recombined into far more complex energy landscapes at inference for incredible extrapolation.

\section{Graph Energy Minimization}
\label{sec:gem}
\begin{figure}[h]
\centering
\includegraphics[width=\linewidth]{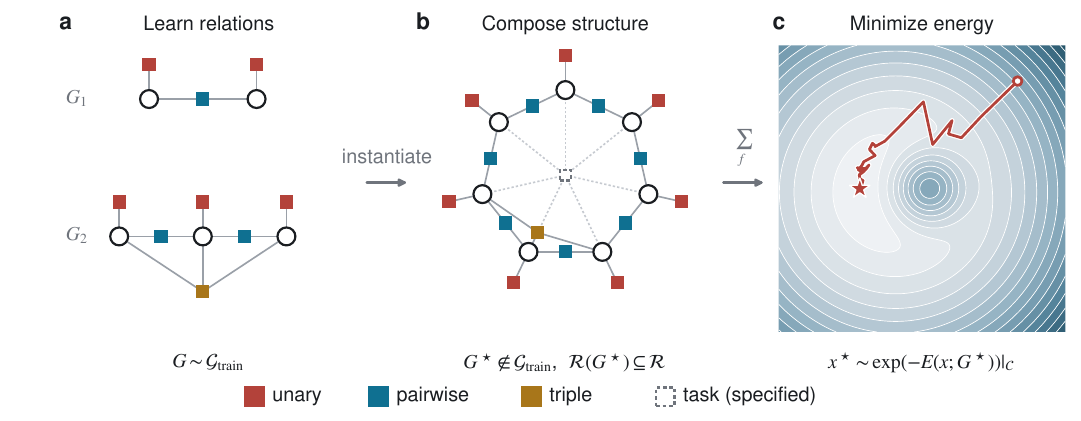}
\caption{\textbf{Illustration of GEM.} \textbf{(a)} Training estimates one energy
per relation type on small structures. \textbf{(b)} Given a new problem, we construct a factor graph with the learned knowledge $\mathcal{R}$. \textbf{(c)} The energies
are composed into one global landscape and the solution is obtained by annealed
minimization.}
\label{fig:gem-method}
\end{figure}

\begin{figure}[h]
\centering
\begin{minipage}{\linewidth}
    \begin{algorithm}[H]
        \algsetup{linenosize=\small}
        \caption{Reasoning with Graph Energy Minimization}
        \label{alg:gem}
        \begin{algorithmic}[1]
        \STATE \textbf{Require} problem instance, structure map $\Phi$, learned
        vocabulary $\{E^{(r)}_\theta\}_{r\in\gR_{\mathrm{learn}}}$, specified
        relations $\gR_{\mathrm{spec}}$, feasible set $\gC$, noise levels
        $\tau_S>\cdots>\tau_1$, recurrence $R$
        \STATE $G=(V,F)\gets\Phi(\text{instance})$
        \STATE $x\sim p(x;\tau_S)$
        \FOR{$\tau=\tau_S,\ldots,\tau_1$}
            \FOR{$j=1,\ldots,R$}
                \STATE $E \gets
                \sum_{f\in F_{\mathrm{learn}}} w_f E^{(r_f)}_\theta(x_{S_f};\tau)
                + \sum_{f\in F_{\mathrm{spec}}} w_f E^{(r_f)}(x_{S_f})$
                \STATE $x \gets
                \Pi_{\gC}\bigl(x-\eta_\tau\nabla_x E+\xi\bigr),
                \quad \xi\sim\gN(0,\sigma_\tau^2 I)$
            \ENDFOR
        \ENDFOR
        \RETURN $x$
        \end{algorithmic}
    \end{algorithm}
\end{minipage}
\end{figure}

GEM represents a structured problem using reusable relation energies and composes them into a global energy landscape at inference time. Instead of learning a monolithic forward mapping tied to a fixed problem size, GEM learns local relations on small structures and instantiates them on unseen structures without changing the learned knowledge. Let $I$ denote a problem instance and $G=\Phi(I)=(V,F)$ its factor graph,
constructed by a deterministic, parameter-free structure map $\Phi$.
Variables $V=\{1,\ldots,n\}$ represent the unknowns
$x=(x_1,\ldots,x_n)$, and each factor $f=(r_f,S_f)\in F$ specifies a relation
type $r_f\in\mathcal{R}$ over a scope $S_f\subseteq V$.
For each $r\in\mathcal{R}$, GEM learns a shared noise-conditioned energy
$E_\theta^{(r)}$, and composes the global energy by
\begin{equation}
E_\theta(x;G,\tau)
=
\sum_{f\in F(G)}
w_f(G)\,
E_\theta^{(r_f)}(x_{S_f};\tau),
\label{eq:gem_assembly}
\end{equation}
where $\tau$ is the noise level and $w_f(G)$ normalizes factor contributions.
Because all factors of type $r$ share the same $E_\theta^{(r)}$, the learned
parameters depend on the bounded relation vocabulary $\mathcal{R}$ rather than the size or topology of $G$.
GEM learns the relation energies jointly on training graphs
$G\sim\mathcal{G}_{\mathrm{train}}$ through $E_\theta(x;G,\tau)$. Given a clean configuration $x$, we perturb it as
$x_\tau=\alpha_\tau x+\sigma_\tau\epsilon$ with
\begin{equation}
\mathcal{L}_{\mathrm{dsm}}(\theta)
=
\mathbb{E}_{G,x,\tau,\epsilon}
\left[
\left\|
\nabla_{x_\tau}E_\theta(x_\tau;G,\tau)
-
c_\tau\epsilon
\right\|_2^2
\right],
\qquad
\epsilon\sim\mathcal{N}(0,I)
\label{eq:gem_training}
\end{equation}
as the objective to be minimized, where $c_\tau$ is determined by the noise parameterization.

At inference time, GEM generalizes to an unseen graph
$G_{\mathrm{test}}\notin\mathcal{G}_{\mathrm{train}}$ provided its relations
remain within the learned vocabulary,
$\mathcal{R}(G_{\mathrm{test}})\subseteq\mathcal{R}_{\mathrm{train}}$.
The learned energies are instantiated according to $G_{\mathrm{test}}$ and
combined with the design objective $\mathcal{J}$:
\begin{equation}
E_{\mathrm{total}}(x;G_{\mathrm{test}},\tau)
=
\sum_{f\in F(G_{\mathrm{test}})}
w_f(G_{\mathrm{test}})
E_\theta^{(r_f)}(x_{S_f};\tau)
+
\lambda\mathcal{J}(x;G_{\mathrm{test}}).
\label{eq:gem_total_energy}
\end{equation}
Starting from noise, GEM minimizes this landscape through annealed projected
updates
\begin{equation}
x_{\tau^-}
=
\Pi_{\mathcal{C}}
\left[
x_\tau
-
\eta_\tau\nabla_x
E_{\mathrm{total}}(x_\tau;G_{\mathrm{test}},\tau)
+
\sigma_\tau\xi
\right],
\qquad
\xi\sim\mathcal{N}(0,I),
\label{eq:gem_inference}
\end{equation}
which approaches
$x^\star=\arg\min_{x\in\mathcal{C}}
E_{\mathrm{total}}(x;G_{\mathrm{test}},0)$
in the zero-temperature limit.
Thus, generalization changes the graph, not the learned knowledge vocabulary: \emph{learn reusable knowledge on simple problems, compose it
into new structures, and reason over those structures at inference time}.

%% file: sections/experiments.tex
\section{Experiments}
\label{sec:experiments}

\begin{figure}[h]
\centering
\includegraphics[width=\linewidth]{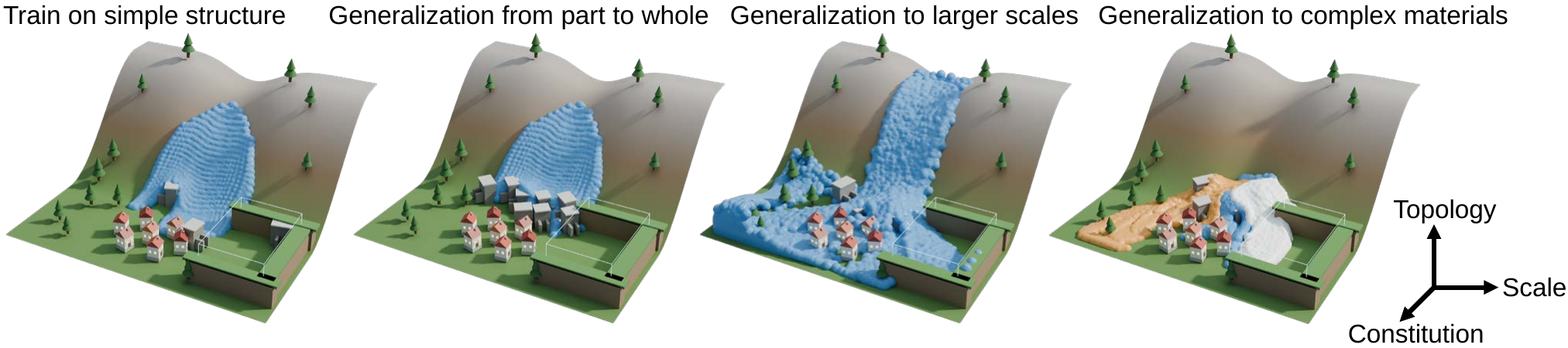}
\caption{\textbf{Train on simple structure, Test on complex structure.} Problem solving requires generalization along three axes: new topology, new scale, and new constitution.}
\label{fig:demo_benchmark}
\end{figure}

\textbf{World settings.}
The environment follows the
particle-based physical systems of \citet{sanchez2020learning,allen2022inverse}
and is simulated by a material point method solver built on the Taichi
framework \citep{hu2019taichi,hu2019difftaichi,hu2018mlsmpm}.
We consider an inverse-design problem of physical systems, \textsc{Protect the Village}, where a fluid is
released into a mountain valley containing a downstream village and a
retention basin. The design objective is to place a limited set of protective
walls that redirect the incoming flow away from the village and toward safe
regions, under a fixed construction budget.  Within this common world, we construct three controlled generalization axes:
\emph{topology} (\textsc{parts}, \S\ref{sec:exp-parts}), which increases the structural complexity of the wall design;
\emph{scale} (\textsc{scale}, \S\ref{sec:exp-scale}), which increases the physical extent of the incoming flow; and
\emph{constitution} (\textsc{material}, \S\ref{sec:exp-material}), which changes the material constituents of the flow.
Each axis varies one aspect of the problem beyond its training regime while
preserving the underlying physics.

\textbf{Backbones.}
We train four surrogate
architectures: GNS
\citep{sanchez2020learning}, Interaction Networks
\citep{battaglia2016interaction}, NRI \citep{kipf2018neural} and DPI-Net
\citep{li2019learning}. Every baseline reads the scene through one of them, and
GEM is evaluated with each in turn: within a backbone group, the GEM row
conditions the energy on that group's backbone, used as a frozen scene encoder
(Supplementary Section~S2.4).

\textbf{Baseline methods.} We compare against these state-of-the-art design methods:
\textbf{(1)} Backprop~\citep{allen2022inverse}, which optimizes the design by gradient descent through the surrogate.
\textbf{(2)} CEM~\citep{rubinstein2004cross}, which optimizes the design with the derivative-free cross-entropy method.
\textbf{(3)} COMs~\citep{trabucco2021coms}, which conservatively fine-tunes the surrogate to over-predict the flood of
the designs its own descent reaches, then runs Backprop on it.
\textbf{(4)} DiffPhyCon~\citep{wei2024diffphycon}, which denoises the design jointly with the
trajectory.
\textbf{(5)} CinDM~\citep{wu2024compositional}, which composes vanilla diffusion models by averaging their noise
predictions over a shared trajectory.
Backprop and CEM are reported with both a one-step and a multi-step surrogate (Supplementary Section~S2.5).

\subsection{Generalization to new topology}
\label{sec:exp-parts}

\begin{figure}[H]
\centering
\includegraphics[width=\linewidth]{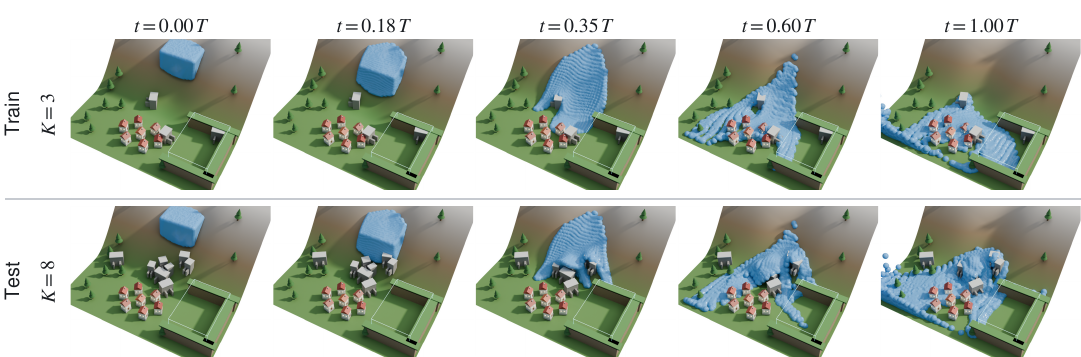}
\caption{\textbf{\textsc{From part to whole}: train on few parts, test on many.} }
\label{fig:tt-parts}
\end{figure}

\textbf{Training.} This axis tests generalization in the \emph{topology} of the design: the same disaster and the same budget, with more design units to place
than were ever seen together. Training contains at most
three wall segments, whereas test instances contain
$K\in\{4,\ldots,8\}$ under the same design budget
(Fig.~\ref{fig:tt-parts}). Each wall is represented by
a design variable $\gamma_k$. Because the flow redirected by one wall becomes
the flow encountered by another, GEM couples every wall to the shared
trajectory $U$ through the same unit energy
$E_\theta^{\mathrm{unit}}(U_{k,w},\gamma_k)$, while interactions between walls
are represented by the paired energy
$E_\theta^{\mathrm{pair}}(\gamma_j,\gamma_k)$. The surrounding fluid dynamics
are represented independently by local flow energies
$E_\theta^{\mathrm{flow}}(U_p)$, together with a shared global energy
$E_\theta^{\mathrm{glob}}$. Training learns these reusable relations only on simple structures:
structure-free floods provide the flow relation, single-wall scenes provide
the unit relation, pairwise wall configurations provide the pair relation.

\textbf{Testing.} At test time, $\Phi$ reuses the same unit energy
once per (wall, time window) and the same pair energy $\binom{K}{2}$ times,
while the flow and global energies remain shared. Their contributions are normalized by the
coverage weights $1/c_p$ and $1/c_w$, and the pairwise contribution by
$1/(K-1)$, so increasing $K$ changes the number of relation instances without
changing learned knowledge. Since every unit relation is coupled through the same trajectory $U$, low
energy requires the trajectory to be compatible
with all $K$ walls. Thus, generalization from three to eight walls is achieved
by changing the topology of the composed problem rather than extrapolating a larger learned model. 

\input{tables/gen_axis_parts}

\textbf{Discussion.} Increasing the number of design units introduces
not only additional degrees of freedom but also new collective behaviors
arising from their interactions. In GEM, the number of instantiated
relations grows with $K$, while the learned parameters $\theta$ remain
unchanged. This separates the complexity of the knowledge that must be
learned from the complexity of the problem that can be solved.

Importantly, the locality of the learned relations does not imply
locality of the resulting design interactions. Consider the effective
design energy
\begin{equation}
    \mathcal{E}_\theta(\gamma;G_K)
    = \min_U E_\theta(U,\gamma;G_K).
\end{equation}
Although $E_\theta$ is constructed from reusable relations, eliminating
the shared trajectory $U$ generally induces non-separable interactions
among the design variables $\{\gamma_k\}_{k=1}^{K}$. Consequently,
collective behaviors that were never observed during training can
emerge from the composition of learned relations at inference time.  The mathematical structure of GEM further facilitates efficient
design optimization. Let $\mathcal{F}(k)$ denote the set of factors
incident to design variable $\gamma_k$. The design gradient can be
expressed as
\begin{equation}
    \nabla_{\gamma_k} E_{\mathrm{total}}
    =
    \sum_{a \in \mathcal{F}(k)}
    \nabla_{\gamma_k} E_{\theta,a}
    + \lambda \nabla_{\gamma_k} J.
\end{equation}
Each design unit therefore receives structured optimization signals
from its relevant physical relations, without differentiating through
the entire forward dynamics. Meanwhile, the shared trajectory $U$
mediates interactions among design units, allowing their individual
updates to produce coordinated changes at the system level.
This combination of localized gradients and global coupling allows
GEM to exploit additional design degrees of freedom while retaining
the physical structure of the optimization problem.

\subsection{Generalization to new scale}
\label{sec:exp-scale}

\begin{figure}[H]
\centering
\includegraphics[width=\linewidth]{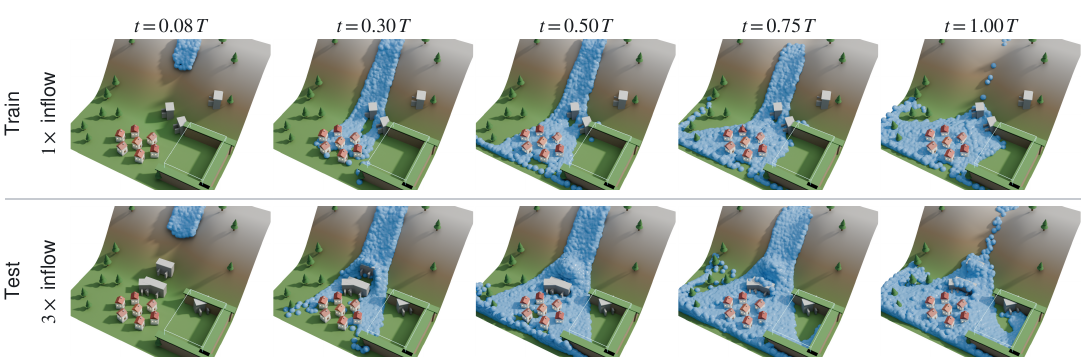}
\caption{\textbf{\textsc{scale}: train on small flood, test on a larger one.}}
\label{fig:tt-scale}
\end{figure}

\textbf{Training.}
This axis tests generalization in the \emph{amount} of physics: the same valley, the same design budget and the same number of design
units, with far more water particles, introducing denser contacts and longer-lived interactions.     Training instances contain $N_1=5{,}040$ water particles, while test instances
contain $N=\ell N_1$ particles for $\ell=2,\ldots,6$ (Fig.~\ref{fig:tt-scale}). The reusable
unit is a local flow represented by a space--time patch $U_p$ and
the shared flow energy $E_\theta^{\mathrm{flow}}(U_p)$. A larger system instead
occupies more patches, increasing the number $|F_{\mathrm{flow}}(N)|$ of relations while keeping $E_\theta^{\mathrm{flow}}$ unchanged.
Each particle $u_i$ is distributed across its overlapping patches by weights
$w_p(u_i)$ satisfying $\sum_p w_p(u_i)=1$. Each patch contribution is normalized by $1/c_p$.
The wall--flow relations
$E_\theta^{\mathrm{unit}}(U_{k,m},\gamma_k)$ remain instantiated on the same
local scopes with normalization $1/c_w$, the wall--wall relations
$E_\theta^{\mathrm{pair}}(\gamma_j,\gamma_k)$ retain the normalization
$1/(K-1)$, which is $1/3$ at the $K=4$ wall segments of this axis. The global energy $E_\theta^{\mathrm{glob}}$ is likewise shared across
all scales. 

\textbf{Testing.}
At test time, scaling from $N_1$ to $6N_1$ changes only how many times the learned local
physics is instantiated. The coverage normalization keeps the contribution at
each coordinate at the scale seen during training, while the relation
vocabulary, local scopes, and parameters $\theta$ remain fixed. Unlike
two-particle-to-$N$-particle composition~\citep{wu2024compositional}, which applies a
pairwise relation to $\binom{N}{2}$ pairs of individuated bodies, GEM represents
the continuum with $O(N)$ local factors. 

\input{tables/gen_axis_scale}

\textbf{Discussion.}
Increasing the physical scale enlarges the dimensionality of the
trajectory $U$ without increasing that of the design $\gamma$.
GEM accommodates this asymmetry by representing the growing physical
system through an increasing number of instances of the same local
energy. Let $P_p$ denote the operator extracting a local patch
$U_p=P_pU$ from the shared trajectory. For fixed patch assignments
and normalization weights $\alpha_p$, the gradient of the composed
flow energy takes the form
\begin{equation}
    \nabla_U E_{\theta,N}^{\mathrm{flow}}
    =
    \sum_{p\in F_{\mathrm{flow}}(N)}
    \alpha_p P_p^\top
    \nabla_{U_p}E_\theta^{\mathrm{flow}}(U_p).
\end{equation}
The global optimization signal is therefore assembled from local
energy gradients, with coverage normalization accounting for
overlapping physical relations. Under bounded local coverage,
the number of contributing flow factors per physical degree of
freedom remains bounded as the system grows.
The computational advantage of this decomposition can be understood
from the curvature of the composed flow energy. For fixed patch
assignments and normalization weights, its Hessian is given by
\begin{equation}
    H_{UU}^{\mathrm{flow}}
    =
    \sum_{p\in F_{\mathrm{flow}}(N)}
    \alpha_p P_p^\top H_p P_p,
    \qquad
    H_p =
    \nabla_{U_p}^{2} E_\theta^{\mathrm{flow}}(U_p).
\end{equation}
Two physical variables $u_i$ and $u_j$ are directly coupled through
the flow energy only if they share a common patch. Consequently,
under bounded patch size and coverage, the number of nonzero
blocks in $H_{UU}^{\mathrm{flow}}$ grows at most linearly with $N$,
rather than quadratically. Moreover, the direct coupling between
the design and the trajectory is determined by the wall--flow
relations,
\begin{equation}
    H_{\gamma_k U}^{\mathrm{unit}}
    =
    \sum_m \frac{1}{c_w}
    \nabla_{\gamma_k U_{k,m}}^2
    E_\theta^{\mathrm{unit}}(U_{k,m},\gamma_k)
    P_{k,m},
\end{equation}
where $P_{k,m}$ extracts the local trajectory associated with wall
$k$ at time window $m$. Thus, each wall interacts directly with
only a subset of the physical degrees of freedom, while its
nonlocal effects are mediated by the coupled flow factors.
This structure avoids explicitly modeling all particle interactions
or differentiating each design variable through the full temporal
evolution of the system.

\subsection{Generalization to new constitution}
\label{sec:exp-material}

\begin{figure}[H]
\centering
\includegraphics[width=\linewidth]{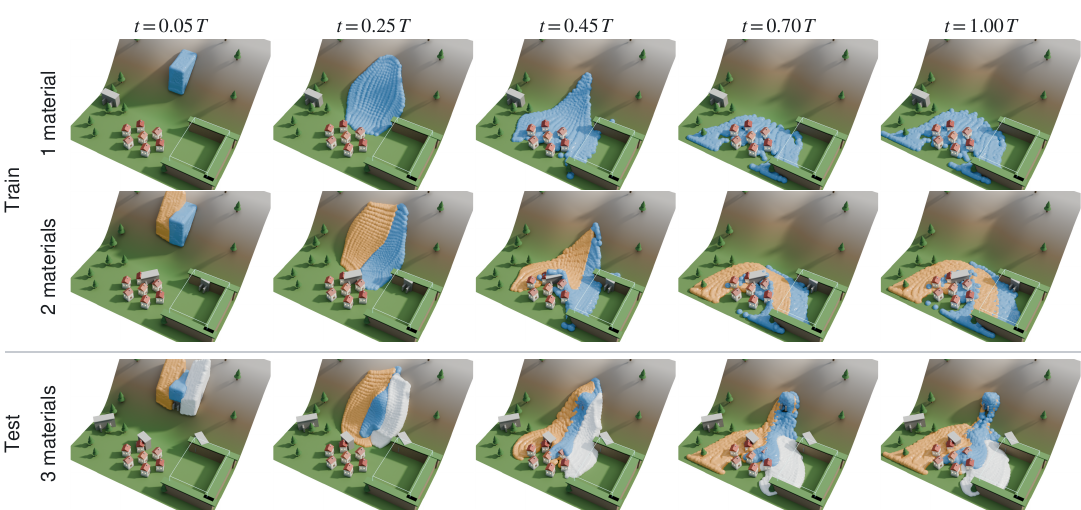}
\caption{\textbf{\textsc{Material}: train on one and two constituents, test
on three.}}
\label{fig:tt-material}
\end{figure}

\textbf{Training.}
This axis tests generalization in \emph{what the system is made of}. The
geometry, the budget and the amount of material are fixed, and only the
constituents change: training releases the materials singly or in pairs, and the
test releases all three together. Each particle carries its material label $m_i$ and
rheological parameters $(\nu_i,\rho_i)$ as intrinsic properties. The shared flow
energy $E_\theta^{\mathrm{flow}}$ reads these properties for all particles within
each local patch $U_p$, while the shared unit energy
$E_\theta^{\mathrm{unit}}$ reads the same material features together with the
local trajectory $U_{k,w}$ and wall variable $\gamma_k$. %

\textbf{Testing.}
At test time, all three materials are released together (Fig.~\ref{fig:tt-material}),
creating ternary scopes that were never observed during training. The structure map $\Phi$, relation vocabulary, and learned parameters remain unchanged: patches near the release lanes may contain familiar single or binary compositions, while patches where the flows merge contain the unseen ternary composition. 

\input{tables/gen_axis_material}

\textbf{Discussion.}
Generalization in constitution requires the model to capture
changes in physical interactions without increasing the
dimensionality of the physical or design space.
Consider a local patch containing three materials, with
$U_p=(U_p^{(1)},U_p^{(2)},U_p^{(3)})$, where $U_p^{(a)}$
denotes the physical variables associated with material $a$.
Writing the material-conditioned flow energy as
$E_p=E_\theta^{\mathrm{flow}}(U_p;Q_p)$,
its Hessian admits a block decomposition
\begin{equation}
    H_p =
    \begin{bmatrix}
        H_{11} & H_{12} & H_{13} \\
        H_{21} & H_{22} & H_{23} \\
        H_{31} & H_{32} & H_{33}
    \end{bmatrix},
    \qquad
    H_{ab} =
    \nabla_{U_p^{(a)}U_p^{(b)}}^2 E_p.
\end{equation}
The diagonal blocks characterize the curvature of the energy
with respect to individual materials, while the off-diagonal
blocks characterize their cross-material coupling.
To see this, consider a local perturbation $\delta U_p$.
The second-order expansion of the energy is
\begin{equation}
    \Delta E_p \approx
    \sum_a g_a^\top \delta U_p^{(a)}
    + \frac{1}{2}\sum_a
    (\delta U_p^{(a)})^\top H_{aa}\delta U_p^{(a)}
    + \sum_{a<b}
    (\delta U_p^{(a)})^\top H_{ab}\delta U_p^{(b)}.
\end{equation}
where $g_a=\nabla_{U_p^{(a)}}E_p$.
The last term captures the energetic contribution of joint
perturbations across different materials. This coupling directly affects the optimization dynamics.
To first order, perturbing the physical state changes the
energy gradient of material $a$ according to $\delta g_a
    \approx
    H_{aa}\delta U_p^{(a)}
    +
    \sum_{b\neq a}H_{ab}\delta U_p^{(b)}.$

Thus, the optimization direction of each material depends
not only on its own physical state but also on the states
of the other materials. Single-material and binary-material
training provide learning signals for intra-material and
cross-material responses, respectively. At test time,
these responses are evaluated jointly through the same
material-conditioned energy function.

Importantly, the local energy is not restricted to a
pairwise-additive form. For a strictly pairwise-additive
energy, the mixed derivative across three distinct
materials necessarily vanishes. In GEM, however,
\begin{equation}
    \frac{\partial H_{ab}}{\partial U_p^{(c)}}
    =
    \frac{\partial^3 E_p}
    {\partial U_p^{(a)}
     \partial U_p^{(b)}
     \partial U_p^{(c)}},
    \qquad a\neq b\neq c\neq a,
\end{equation}
is not constrained to vanish wherever the energy is
three times differentiable.
The presence of a third material can therefore modify
the effective coupling between two other materials,
rather than merely introducing additional pairwise
interactions. This gives GEM the representational capacity
to express composition-dependent physical interactions.

The material dependence further enters the design
optimization through the unit energy. Let
$\mathbf{r}_i=(\nu_i,\rho_i)$ denote the rheological
properties of particle $i$. For fixed local scopes
and normalization weights, the sensitivity of the
unit-energy design gradient to these properties is $\frac{\partial g_k^{\mathrm{unit}}}
    {\partial \mathbf{r}_i}
    =
    \sum_{w:\,i\in U_{k,w}}
    \frac{1}{c_w}
    \frac{\partial^2 E_\theta^{\mathrm{unit}}}
    {\partial \mathbf{r}_i\partial\gamma_k}.$ Consequently, changes in material properties can alter
the optimization direction of a wall without changing
the learned parameters. The combination of cross-material
coupling in the flow energy and material-dependent design
gradients in the unit energy enables adaptive designs to heterogeneous physical
systems.

\subsection{Scaling inverse design through inference-time computation}
\label{sec:exp-claims-compute}
\label{sec:exp-itscaling}

\begin{figure}[!t]
\centering
\includegraphics[width=\linewidth]{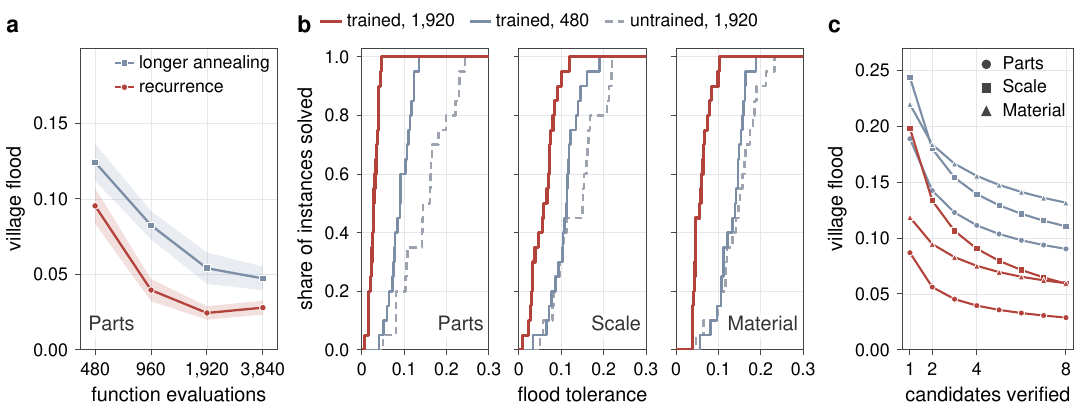}
\caption{\textbf{Learned energies enable effective inference-time scaling.}
\textbf{a}, Design quality under different computational schedules
on topology ($K{=}6$).
\textbf{b}, Fraction of instances solved at varying flood tolerances
with trained and untrained unit energies.
\textbf{c}, Expected design quality after verifying $k$ of eight
candidates at different computational budgets.}
\label{fig:abl-compute}
\end{figure}

A central question in scaling inverse design is whether improved
solutions require learning additional knowledge or can instead
be obtained through additional computation over existing knowledge.
GEM separates these two processes: the learned parameters $\theta$
determine the energy landscape, while inference-time computation
determines how this landscape is explored.
We investigate this distinction across the three generalization
axes, evaluating designs with the ground-truth simulator under
matched material.

\textbf{Scaling design through inference-time computation.}
Let $\gamma^{(B)}$ denote a design obtained under a computational
budget $B$. With the learned parameters $\theta$ fixed, increasing
$B$ improves design quality across all three generalization axes
(Fig.~\ref{fig:abl-compute}b).
The improvement extends beyond the best candidate to the
distribution of generated designs
(Fig.~\ref{fig:abl-scaling}), indicating that additional computation improves the generation
of designs, not merely increasing the opportunity to select a favorable solution.

\textbf{Learned energies enable effective computation.}
The effectiveness of additional computation depends on both
the learned energy landscape and the manner in which it is
explored.
For a composed energy $E_\theta$, an optimization step follows
a direction determined by $-\nabla_x E_\theta(x)
    =
    -\sum_{a\in F}\nabla_x E_{\theta,a}(x),$ where $x=(U,\gamma)$ and $F$ denotes the instantiated relations.
Additional computation repeatedly integrates these relational
optimization signals, allowing the physical trajectory and design
to undergo coordinated refinement.
Recurrence provides more effective refinement than extending
a single annealing process on topology
(Fig.~\ref{fig:abl-compute}a).
Replacing the learned unit energy with an untrained counterpart
substantially weakens the benefits of additional computation
(Fig.~\ref{fig:abl-compute}b).
These results suggest that inference-time scaling depends on
the structure of the learned energy landscape, rather than
computation alone.

\textbf{Reusability of learned knowledge.}
\label{sec:exp-claims-reuse}
The additive structure of GEM allows individual components of
the learned energy landscape to be independently examined
and exchanged.
In particular, replacing a relation energy trained in regime
$A$ with its counterpart from regime $B$ gives $E_{A\leftarrow B}(x)
    =
    E_A(x)-E_A^{\mathrm{unit}}(x)
    +E_B^{\mathrm{unit}}(x).$ Ablating individual relations identifies the unit energy as
particularly important for design quality.
Transplanting this energy from an independently trained topology
model into the scale and constitution models improves design
quality relative to an untrained counterpart, without parameter
adaptation, and preserves the benefits of additional computation.
The transferred energies do not consistently match those learned
in the target regime, indicating that reusable physical knowledge
can coexist with regime-specific information.

\textbf{Limitations of inference-time scaling.}
The learned energy is more effective at guiding the generation
of designs than at ranking the final candidates, for which
simulator-based verification remains important.
Moreover, the benefits of additional computation depend on
the learned landscape and are not universal across optimization
schedules or training runs.

\begin{figure}[p]
\centering
\includegraphics[width=\linewidth]{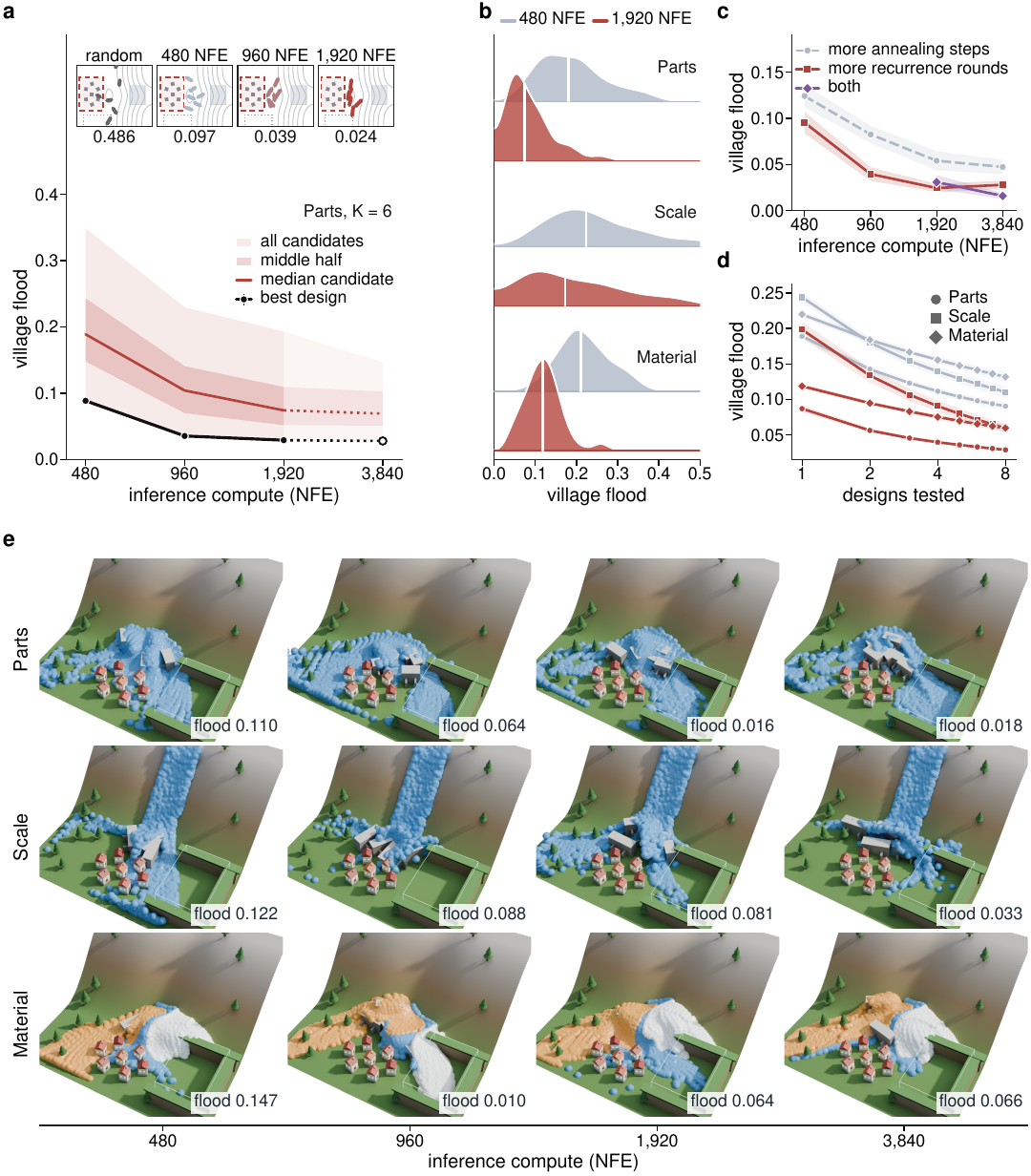}
\caption{\textbf{Inference-time computation improves the distribution of designs.}}
\label{fig:abl-scaling}
\end{figure}
\begin{figure}[t]
\ContinuedFloat
\caption[]{\textbf{a}, Evolution of design quality with increasing computation
on \textsc{parts} ($K{=}6$).
Insets show representative designs and their village flood.
\textbf{b}, Distributions of village flood across three
generalization axes.
\textbf{c}, Design quality under different allocations
of a fixed computational budget.
\textbf{d}, Expected village flood after verifying
$k$ of eight candidates under matched material usage
(grey: $480$ evaluations; red: $1{,}920$).
\textbf{e}, Qualitative demonstrations of scaling inference-time compute:
best design at each compute level on the three axes, with its village flood.}
\end{figure}

\subsection{Reusability and composition of learned energy representations}
\label{sec:exp-mechanism}

\begin{figure*}[!h]
    \centering
    \includegraphics[width=\textwidth]{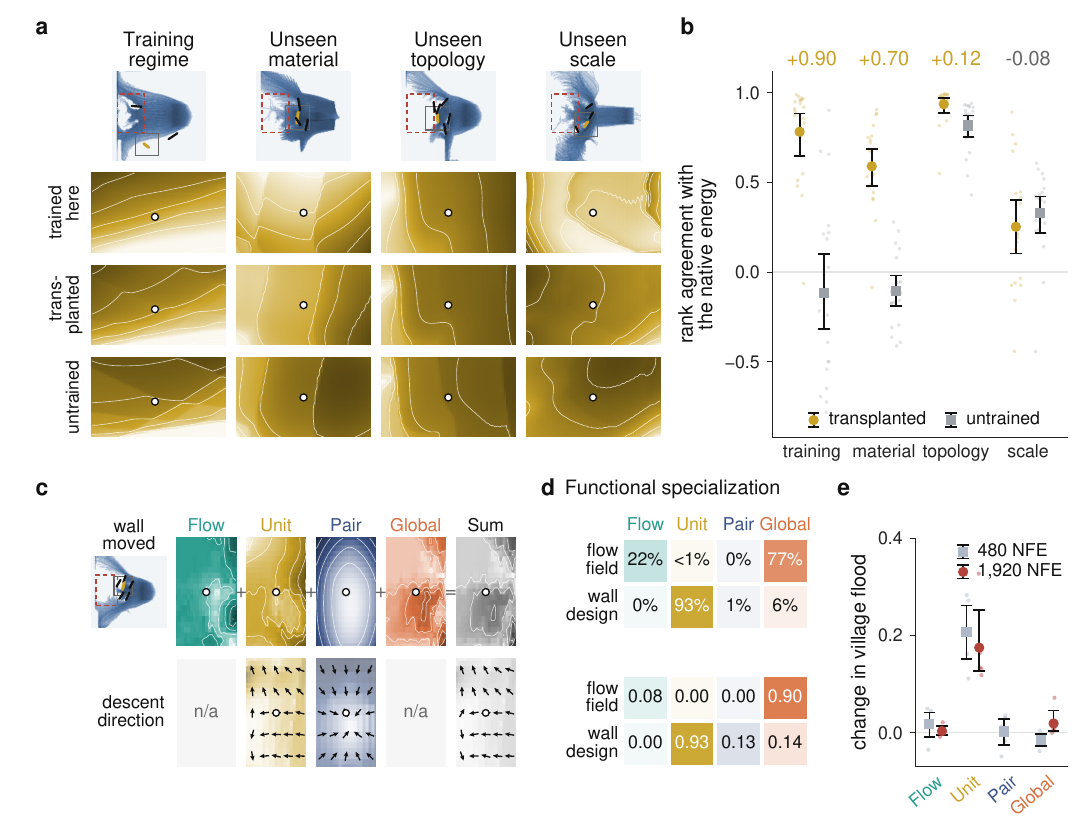}
    \caption{\textbf{Geometric composition and functional
    specialization of learned energies.}
    \textbf{a}, Native, transplanted and untrained unit-energy
    landscapes across physical regimes, evaluated at fixed flow.
    \textbf{b}, Landscape agreement after controlling for local
    water mass ($n{=}20$ per regime).
    \textbf{c}, Individual and composed energy landscapes
    (top) and their wall-position descent fields (bottom).
    \textbf{d}, Relative gradient magnitudes and directional
    alignment across physical and design variables.
    \textbf{e}, Effect of removing individual relation energies
    on design quality ($n{=}5$).
    Error intervals in \textbf{b,e} indicate $95\%$ bootstrap
    confidence intervals.}
    \label{fig:gem_mechanism}
\end{figure*}

We examine the learned energy landscapes to understand
what knowledge is transferred across regimes and how
individual relations contribute to design optimization
(Fig.~\ref{fig:gem_mechanism};
Supplementary Section~S4.1).

\textbf{Transferability of energy landscapes.}
We compare native, transplanted and untrained unit-energy
landscapes by varying the wall position under fixed flow
(Fig.~\ref{fig:gem_mechanism}a).
After controlling for local water mass, the transplanted
energy exhibits substantially greater agreement with the
native energy than the untrained counterpart under unseen
material compositions ($0.59$ versus $-0.11$) and within
the training regime ($0.78$ versus $-0.12$).
Under unseen topology, both exhibit high agreement
($0.94$ versus $0.82$), indicating a strong architectural
prior. At larger physical scales, landscape agreement
does not explain the benefits of energy transfer
($0.25$ versus $0.33$;
Fig.~\ref{fig:gem_mechanism}b).

\textbf{Geometric composition of energy landscapes.}
Individual relation energies induce distinct optimization
vector fields (Fig.~\ref{fig:gem_mechanism}c).
The unit energy guides wall placement relative to the
surrounding flow, while the pair energy governs the
relative configuration of walls, with a gradient magnitude
approximately twenty times smaller.
Neither the flow nor the global energy directly contributes
to wall-position gradients.
Consequently, the composed descent field follows
that of the unit energy (mean cosine similarity $0.98$).

\textbf{Functional specialization of learned energies.}
The relation energies exhibit distinct roles in joint
optimization: the unit energy accounts for $93\%$ of the
design gradient magnitude, while the global and flow
energies account for $77\%$ and $22\%$ of the physical
gradient magnitude, respectively
(Fig.~\ref{fig:gem_mechanism}d).
Gradient magnitude, however, does not directly determine
functional importance. Removing the unit energy increases
village flood by $0.21$ and $0.18$ at the two computational
budgets, respectively, whereas removing other relations
changes it by at most $0.02$ in the evaluated settings
(Fig.~\ref{fig:gem_mechanism}e).
These results identify the unit energy as a transferable
representation of local design--physics compatibility
and a principal contributor to design optimization.

\subsection{Emergence of effective designs through iterative energy minimization}
\label{sec:exp-emergence}

\begin{figure*}[!t]
    \centering
    \includegraphics[width=\textwidth]{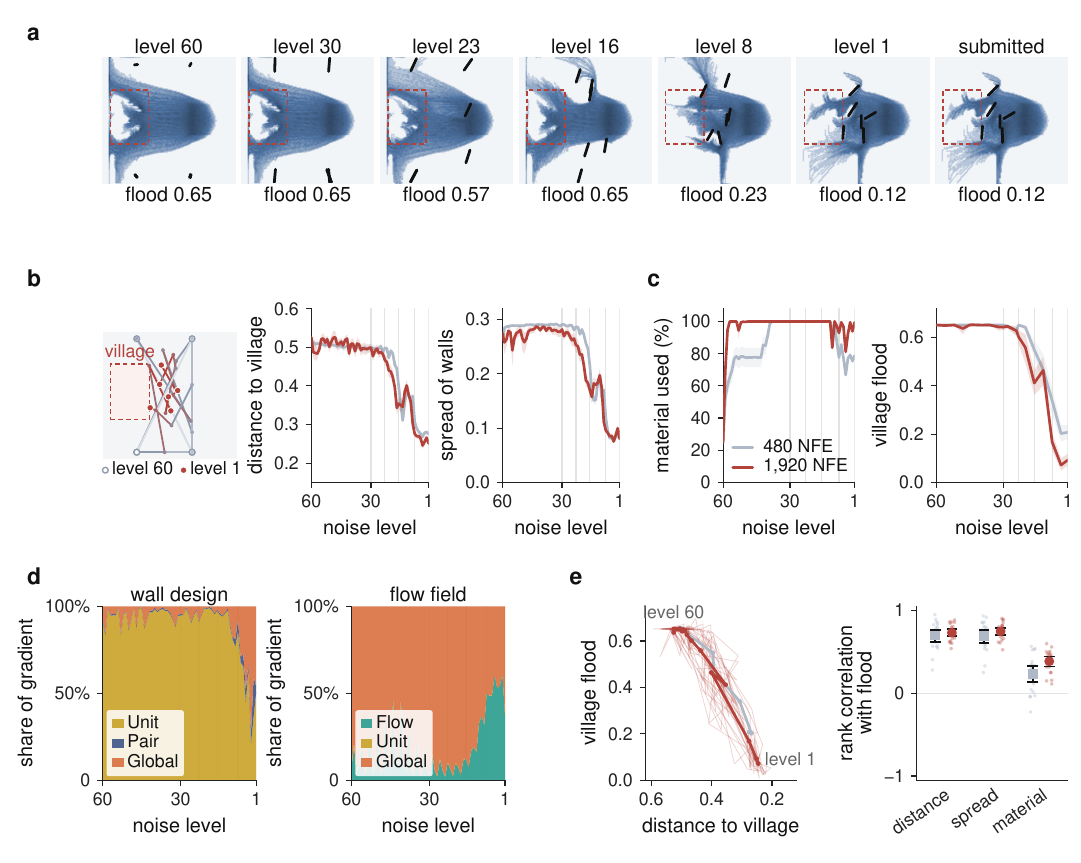}
    \caption{\textbf{Emergence of effective designs through
    iterative energy minimization} (\textsc{parts}, $K{=}6$).
    \textbf{a}, Evolution of a representative design and its
    simulated physical outcomes.
    \textbf{b}, Spatial trajectories, distance to the village
    and spread of design units.
    \textbf{c}, Material utilization and design performance
    throughout optimization.
    \textbf{d}, Temporal evolution of relation-specific
    gradient contributions.
    \textbf{e}, Associations between spatial organization,
    material utilization and village flood.
    Grey and red denote $480$ and $1{,}920$ function
    evaluations, respectively.
    Curves in \textbf{b,c} and correlation estimates in
    \textbf{e} show means and $95\%$ bootstrap confidence
    intervals across instances.}
    \label{fig:gem_emergence}
\end{figure*}

To understand how effective designs emerge, we trace the
optimization trajectories of the highest-ranked candidates
and evaluate their intermediate configurations with the
ground-truth simulator across $20$ test instances
($K{=}6$; Fig.~\ref{fig:gem_emergence};
Supplementary Section~S4.1).
Iterative energy minimization transforms initially ineffective
configurations into organized barriers, reducing village flood
from $0.51$ to $0.09$ with four recurrence rounds, compared
with $0.56$ to $0.21$ with one round.

This improvement exhibits two distinct stages: material
allocation followed by spatial reorganization.
While the construction budget is reached early with four
recurrence rounds, most of the improvement occurs later,
as the walls form a more compact configuration and approach
the village (Fig.~\ref{fig:gem_emergence}b,c).
To understand how such collective organization can emerge
from individual energy gradients, let $\mathbf{r}_k$ denote
the position of design unit $k$ and define the spatial
dispersion of the design as $S =
    \frac{1}{K}\sum_{k=1}^{K}
    \|\mathbf{r}_k-\bar{\mathbf{r}}\|^2,
    \bar{\mathbf{r}} =
    \frac{1}{K}\sum_{k=1}^{K}\mathbf{r}_k.$ Under a continuous gradient-flow approximation,
$\dot{\mathbf{r}}_k =
-\nabla_{\mathbf{r}_k}E_{\mathrm{total}}$,
the evolution of spatial dispersion satisfies $\frac{\mathrm{d}S}{\mathrm{d}t}
    =
    -\frac{2}{K}\sum_{k=1}^{K}
    (\mathbf{r}_k-\bar{\mathbf{r}})^\top
    \nabla_{\mathbf{r}_k}E_{\mathrm{total}}.$ 
    
Collective contraction therefore occurs when the individual
energy descent directions have a net inward projection
towards the centre of the design.
The additive structure of GEM further decomposes this
collective response into contributions from individual
relation energies and the design objective.
Spatial organization can thus arise from the composition
of local optimization directions without explicitly
minimizing spatial dispersion.

Consistent with this interpretation, village flood is more
strongly correlated with spatial spread and distance to
the village ($0.75$ and $0.73$, respectively) than with
material usage ($0.39$; Fig.~\ref{fig:gem_emergence}e).
Meanwhile, the relative contributions of the learned energies
evolve throughout optimization (Fig.~\ref{fig:gem_emergence}d).
The unit energy dominates design optimization during most
of the process, while the contributions of the global energy
to design refinement and the flow energy to trajectory
refinement increase towards the final stages.
These observations suggest that effective designs emerge
through the progressive coordination of individual design
units within a dynamically evolving energy landscape.

%% file: tables/gen_axis_parts.tex
\begin{table}[!t]
\centering
\caption{Generalization across \textsc{parts}: train on $K\le3$, test on $4\le K\le8$.}
\label{tab:main_parts}
\resizebox{0.95\textwidth}{!}{%
\begin{tabular}{l l ccccc}
\toprule
 & & \multicolumn{5}{c}{Village flood $\downarrow$} \\
\cmidrule(lr){3-7}
Backbone & Method & $K{=}4$ & $K{=}5$ & $K{=}6$ & $K{=}7$ & $K{=}8$ \\
\midrule
\multirow{8}{*}{GNS} & Backprop (1-step) & 0.406\std{0.121} & 0.452\std{0.070} & 0.294\std{0.087} & 0.363\std{0.165} & 0.283\std{0.120} \\
 & Backprop (multi-step) & 0.482\std{0.087} & 0.453\std{0.129} & 0.452\std{0.054} & 0.385\std{0.206} & 0.271\std{0.177} \\
 & CEM (1-step) & 0.247\std{0.104} & 0.256\std{0.082} & 0.150\std{0.069} & 0.165\std{0.063} & 0.157\std{0.030} \\
 & CEM (multi-step) & 0.314\std{0.046} & 0.328\std{0.138} & 0.237\std{0.160} & 0.209\std{0.087} & 0.239\std{0.102} \\
 & COMs & 0.420\std{0.042} & 0.396\std{0.082} & 0.364\std{0.050} & 0.367\std{0.178} & 0.293\std{0.137} \\
 & DiffPhyCon & 0.303\std{0.036} & 0.303\std{0.049} & 0.249\std{0.118} & 0.209\std{0.122} & 0.145\std{0.055} \\
 & CinDM & 0.293\std{0.052} & 0.249\std{0.067} & 0.290\std{0.071} & 0.198\std{0.134} & 0.184\std{0.069} \\
 & \textbf{GEM (Ours)} & \textbf{0.057\std{0.019}} & \textbf{0.036\std{0.019}} & \textbf{0.024\std{0.010}} & \textbf{0.026\std{0.020}} & \textbf{0.024\std{0.012}} \\
\midrule
\multirow{8}{*}{IN} & Backprop (1-step) & 0.464\std{0.132} & 0.449\std{0.089} & 0.401\std{0.138} & 0.395\std{0.079} & 0.336\std{0.072} \\
 & Backprop (multi-step) & 0.359\std{0.090} & 0.337\std{0.121} & 0.376\std{0.082} & 0.367\std{0.064} & 0.248\std{0.120} \\
 & CEM (1-step) & 0.248\std{0.038} & 0.225\std{0.054} & 0.196\std{0.083} & 0.227\std{0.105} & 0.118\std{0.057} \\
 & CEM (multi-step) & 0.346\std{0.073} & 0.240\std{0.057} & 0.231\std{0.068} & 0.211\std{0.115} & 0.195\std{0.078} \\
 & COMs & 0.372\std{0.127} & 0.395\std{0.155} & 0.366\std{0.103} & 0.355\std{0.082} & 0.346\std{0.201} \\
 & DiffPhyCon & 0.304\std{0.080} & 0.279\std{0.063} & 0.219\std{0.055} & 0.242\std{0.057} & 0.184\std{0.070} \\
 & CinDM & 0.325\std{0.083} & 0.267\std{0.103} & 0.227\std{0.139} & 0.249\std{0.071} & 0.160\std{0.046} \\
 & \textbf{GEM (Ours)} & \textbf{0.062\std{0.039}} & \textbf{0.028\std{0.005}} & \textbf{0.024\std{0.021}} & \textbf{0.037\std{0.029}} & \textbf{0.022\std{0.017}} \\
\midrule
\multirow{8}{*}{NRI} & Backprop (1-step) & 0.431\std{0.180} & 0.477\std{0.080} & 0.415\std{0.092} & 0.335\std{0.121} & 0.340\std{0.102} \\
 & Backprop (multi-step) & 0.368\std{0.094} & 0.335\std{0.073} & 0.353\std{0.085} & 0.296\std{0.096} & 0.328\std{0.111} \\
 & CEM (1-step) & 0.352\std{0.077} & 0.311\std{0.075} & 0.211\std{0.068} & 0.221\std{0.155} & 0.188\std{0.099} \\
 & CEM (multi-step) & 0.301\std{0.156} & 0.278\std{0.054} & 0.296\std{0.106} & 0.217\std{0.104} & 0.229\std{0.122} \\
 & COMs & 0.290\std{0.085} & 0.373\std{0.080} & 0.280\std{0.071} & 0.193\std{0.099} & 0.251\std{0.084} \\
 & DiffPhyCon & 0.353\std{0.075} & 0.242\std{0.085} & 0.226\std{0.044} & 0.203\std{0.078} & 0.176\std{0.054} \\
 & CinDM & 0.317\std{0.092} & 0.232\std{0.118} & 0.195\std{0.142} & 0.183\std{0.043} & 0.192\std{0.073} \\
 & \textbf{GEM (Ours)} & \textbf{0.048\std{0.024}} & \textbf{0.034\std{0.020}} & \textbf{0.034\std{0.044}} & \textbf{0.020\std{0.011}} & \textbf{0.018\std{0.015}} \\
\midrule
\multirow{8}{*}{DPI} & Backprop (1-step) & 0.297\std{0.109} & 0.382\std{0.101} & 0.338\std{0.141} & 0.346\std{0.133} & 0.320\std{0.099} \\
 & Backprop (multi-step) & 0.406\std{0.095} & 0.476\std{0.106} & 0.301\std{0.102} & 0.328\std{0.133} & 0.315\std{0.136} \\
 & CEM (1-step) & 0.325\std{0.098} & 0.285\std{0.090} & 0.283\std{0.133} & 0.175\std{0.092} & 0.207\std{0.064} \\
 & CEM (multi-step) & 0.213\std{0.060} & 0.139\std{0.017} & 0.118\std{0.040} & 0.110\std{0.069} & 0.116\std{0.079} \\
 & COMs & 0.341\std{0.128} & 0.353\std{0.095} & 0.299\std{0.024} & 0.181\std{0.070} & 0.265\std{0.069} \\
 & DiffPhyCon & 0.300\std{0.051} & 0.280\std{0.049} & 0.263\std{0.052} & 0.227\std{0.096} & 0.191\std{0.058} \\
 & CinDM & 0.344\std{0.029} & 0.190\std{0.039} & 0.240\std{0.100} & 0.112\std{0.097} & 0.151\std{0.071} \\
 & \textbf{GEM (Ours)} & \textbf{0.051\std{0.035}} & \textbf{0.032\std{0.024}} & \textbf{0.018\std{0.017}} & \textbf{0.023\std{0.019}} & \textbf{0.017\std{0.012}} \\
\bottomrule
\end{tabular}}
\end{table}

%% file: tables/gen_axis_scale.tex
\begin{table}[!t]
\centering
\caption{Generalization across \textsc{scale}: train on $1\times$ inflow, test on $2\times$--$6\times$.}
\label{tab:main_scale}
\resizebox{0.95\textwidth}{!}{%
\begin{tabular}{l l ccccc}
\toprule
 & & \multicolumn{5}{c}{Village flood $\downarrow$} \\
\cmidrule(lr){3-7}
Backbone & Method & $2\times$ & $3\times$ & $4\times$ & $5\times$ & $6\times$ \\
\midrule
\multirow{8}{*}{GNS} & Backprop (1-step) & 0.321\std{0.116} & 0.345\std{0.087} & 0.296\std{0.081} & 0.294\std{0.017} & 0.292\std{0.117} \\
 & Backprop (multi-step) & 0.350\std{0.079} & 0.312\std{0.066} & 0.245\std{0.075} & 0.252\std{0.044} & 0.283\std{0.044} \\
 & CEM (1-step) & 0.316\std{0.078} & 0.269\std{0.071} & 0.280\std{0.069} & 0.250\std{0.087} & 0.291\std{0.081} \\
 & CEM (multi-step) & 0.207\std{0.081} & 0.207\std{0.068} & 0.181\std{0.059} & 0.175\std{0.036} & 0.243\std{0.040} \\
 & COMs & 0.342\std{0.069} & 0.376\std{0.103} & 0.329\std{0.128} & 0.279\std{0.094} & 0.290\std{0.067} \\
 & DiffPhyCon & 0.246\std{0.095} & 0.244\std{0.056} & 0.202\std{0.046} & 0.193\std{0.040} & 0.219\std{0.086} \\
 & CinDM & 0.178\std{0.041} & 0.188\std{0.080} & 0.179\std{0.045} & 0.195\std{0.031} & 0.220\std{0.044} \\
 & \textbf{GEM (Ours)} & \textbf{0.100\std{0.017}} & \textbf{0.140\std{0.022}} & \textbf{0.134\std{0.030}} & \textbf{0.159\std{0.029}} & \textbf{0.163\std{0.027}} \\
\midrule
\multirow{8}{*}{IN} & Backprop (1-step) & 0.267\std{0.061} & 0.363\std{0.115} & 0.250\std{0.096} & 0.298\std{0.035} & 0.310\std{0.149} \\
 & Backprop (multi-step) & 0.290\std{0.094} & 0.299\std{0.065} & 0.317\std{0.120} & 0.275\std{0.061} & 0.356\std{0.108} \\
 & CEM (1-step) & 0.229\std{0.079} & 0.262\std{0.091} & 0.250\std{0.029} & 0.256\std{0.049} & 0.256\std{0.033} \\
 & CEM (multi-step) & 0.317\std{0.105} & 0.242\std{0.063} & 0.273\std{0.036} & 0.249\std{0.056} & 0.306\std{0.069} \\
 & COMs & 0.303\std{0.110} & 0.289\std{0.057} & 0.260\std{0.069} & 0.304\std{0.084} & 0.230\std{0.057} \\
 & DiffPhyCon & 0.196\std{0.056} & 0.232\std{0.068} & 0.200\std{0.045} & 0.192\std{0.033} & 0.205\std{0.069} \\
 & CinDM & 0.216\std{0.114} & 0.200\std{0.030} & 0.193\std{0.050} & 0.213\std{0.064} & 0.199\std{0.054} \\
 & \textbf{GEM (Ours)} & \textbf{0.102\std{0.020}} & \textbf{0.130\std{0.022}} & \textbf{0.141\std{0.017}} & \textbf{0.169\std{0.023}} & \textbf{0.178\std{0.020}} \\
\midrule
\multirow{8}{*}{NRI} & Backprop (1-step) & 0.322\std{0.083} & 0.317\std{0.157} & 0.337\std{0.052} & 0.303\std{0.041} & 0.334\std{0.044} \\
 & Backprop (multi-step) & 0.266\std{0.192} & 0.326\std{0.132} & 0.288\std{0.088} & 0.286\std{0.068} & 0.298\std{0.123} \\
 & CEM (1-step) & 0.225\std{0.073} & 0.216\std{0.071} & 0.258\std{0.064} & 0.283\std{0.056} & 0.284\std{0.087} \\
 & CEM (multi-step) & 0.245\std{0.060} & 0.216\std{0.048} & 0.245\std{0.048} & 0.217\std{0.028} & 0.206\std{0.046} \\
 & COMs & 0.297\std{0.164} & 0.259\std{0.095} & 0.302\std{0.167} & 0.278\std{0.067} & 0.280\std{0.062} \\
 & DiffPhyCon & 0.244\std{0.062} & 0.235\std{0.057} & 0.227\std{0.086} & 0.214\std{0.074} & 0.238\std{0.067} \\
 & CinDM & 0.183\std{0.047} & 0.172\std{0.035} & 0.180\std{0.011} & 0.220\std{0.047} & 0.186\std{0.034} \\
 & \textbf{GEM (Ours)} & \textbf{0.111\std{0.034}} & \textbf{0.130\std{0.036}} & \textbf{0.147\std{0.016}} & \textbf{0.150\std{0.014}} & \textbf{0.169\std{0.023}} \\
\midrule
\multirow{8}{*}{DPI} & Backprop (1-step) & 0.308\std{0.123} & 0.338\std{0.072} & 0.381\std{0.073} & 0.288\std{0.058} & 0.261\std{0.050} \\
 & Backprop (multi-step) & 0.280\std{0.033} & 0.312\std{0.040} & 0.323\std{0.096} & 0.331\std{0.037} & 0.315\std{0.094} \\
 & CEM (1-step) & 0.246\std{0.061} & 0.266\std{0.057} & 0.256\std{0.037} & 0.269\std{0.038} & 0.238\std{0.044} \\
 & CEM (multi-step) & 0.364\std{0.096} & 0.267\std{0.083} & 0.274\std{0.121} & 0.353\std{0.157} & 0.296\std{0.101} \\
 & COMs & 0.316\std{0.078} & 0.263\std{0.061} & 0.261\std{0.059} & 0.347\std{0.090} & 0.335\std{0.077} \\
 & DiffPhyCon & 0.234\std{0.070} & 0.212\std{0.076} & 0.238\std{0.120} & 0.178\std{0.034} & 0.204\std{0.062} \\
 & CinDM & 0.190\std{0.075} & 0.196\std{0.062} & 0.190\std{0.074} & 0.202\std{0.072} & 0.194\std{0.034} \\
 & \textbf{GEM (Ours)} & \textbf{0.096\std{0.017}} & \textbf{0.136\std{0.047}} & \textbf{0.153\std{0.019}} & \textbf{0.164\std{0.024}} & \textbf{0.164\std{0.023}} \\
\bottomrule
\end{tabular}}
\end{table}

%% file: tables/gen_axis_material.tex
\begin{table}[!t]
\centering
\caption{Generalization across \textsc{material}: train on single + binary, test on the ternary mixture. \emph{Overall} is the village flood; \emph{Water} and \emph{Rock} are the fractions of those materials that reach the village, and \emph{Snow} the fraction that reaches the retention basin.}
\label{tab:main_material}
\resizebox{0.95\textwidth}{!}{%
\begin{tabular}{l l cccc}
\toprule
 & & \multicolumn{3}{c}{Village flood $\downarrow$} & Basin capture $\uparrow$ \\
\cmidrule(lr){3-5}\cmidrule(lr){6-6}
Backbone & Method & Overall & Water & Rock & Snow \\
\midrule
\multirow{8}{*}{GNS} & Backprop (1-step) & 0.279\std{0.027} & 0.390\std{0.300} & 0.287\std{0.190} & 0.289\std{0.124} \\
 & Backprop (multi-step) & 0.319\std{0.030} & 0.482\std{0.214} & 0.326\std{0.242} & 0.223\std{0.130} \\
 & CEM (1-step) & 0.234\std{0.059} & 0.242\std{0.098} & 0.313\std{0.082} & 0.232\std{0.241} \\
 & CEM (multi-step) & 0.258\std{0.032} & 0.311\std{0.105} & 0.372\std{0.158} & 0.059\std{0.062} \\
 & COMs & 0.298\std{0.037} & 0.461\std{0.317} & 0.281\std{0.196} & \textbf{0.335\std{0.272}} \\
 & DiffPhyCon & 0.258\std{0.082} & 0.521\std{0.226} & 0.170\std{0.076} & 0.241\std{0.224} \\
 & CinDM & 0.229\std{0.043} & 0.298\std{0.272} & 0.237\std{0.182} & 0.193\std{0.220} \\
 & \textbf{GEM (Ours)} & \textbf{0.087\std{0.021}} & \textbf{0.121\std{0.062}} & \textbf{0.113\std{0.095}} & 0.272\std{0.121} \\
\midrule
\multirow{8}{*}{IN} & Backprop (1-step) & 0.280\std{0.065} & 0.291\std{0.163} & 0.376\std{0.116} & 0.179\std{0.156} \\
 & Backprop (multi-step) & 0.251\std{0.053} & 0.481\std{0.169} & 0.244\std{0.143} & \textbf{0.344\std{0.268}} \\
 & CEM (1-step) & 0.211\std{0.043} & 0.217\std{0.097} & 0.312\std{0.118} & 0.153\std{0.172} \\
 & CEM (multi-step) & 0.275\std{0.108} & 0.367\std{0.112} & 0.319\std{0.229} & 0.172\std{0.140} \\
 & COMs & 0.284\std{0.075} & 0.401\std{0.177} & 0.291\std{0.231} & 0.227\std{0.082} \\
 & DiffPhyCon & 0.218\std{0.047} & 0.381\std{0.129} & 0.228\std{0.126} & 0.267\std{0.315} \\
 & CinDM & 0.221\std{0.043} & 0.428\std{0.195} & 0.197\std{0.141} & 0.180\std{0.176} \\
 & \textbf{GEM (Ours)} & \textbf{0.085\std{0.011}} & \textbf{0.149\std{0.068}} & \textbf{0.092\std{0.048}} & 0.169\std{0.112} \\
\midrule
\multirow{8}{*}{NRI} & Backprop (1-step) & 0.343\std{0.091} & 0.511\std{0.250} & 0.323\std{0.049} & 0.294\std{0.167} \\
 & Backprop (multi-step) & 0.346\std{0.024} & 0.430\std{0.197} & 0.390\std{0.191} & 0.209\std{0.167} \\
 & CEM (1-step) & 0.212\std{0.043} & 0.226\std{0.141} & 0.336\std{0.143} & 0.119\std{0.088} \\
 & CEM (multi-step) & 0.263\std{0.048} & 0.362\std{0.137} & 0.374\std{0.143} & 0.215\std{0.133} \\
 & COMs & 0.327\std{0.049} & 0.391\std{0.186} & 0.386\std{0.086} & 0.273\std{0.110} \\
 & DiffPhyCon & 0.218\std{0.032} & 0.300\std{0.100} & 0.300\std{0.069} & 0.165\std{0.186} \\
 & CinDM & 0.230\std{0.059} & 0.433\std{0.143} & 0.223\std{0.122} & \textbf{0.435\std{0.282}} \\
 & \textbf{GEM (Ours)} & \textbf{0.101\std{0.021}} & \textbf{0.183\std{0.103}} & \textbf{0.097\std{0.070}} & 0.358\std{0.215} \\
\midrule
\multirow{8}{*}{DPI} & Backprop (1-step) & 0.320\std{0.094} & 0.491\std{0.157} & 0.284\std{0.093} & 0.321\std{0.136} \\
 & Backprop (multi-step) & 0.309\std{0.100} & 0.579\std{0.250} & 0.268\std{0.096} & 0.292\std{0.201} \\
 & CEM (1-step) & 0.259\std{0.063} & 0.441\std{0.236} & 0.208\std{0.180} & 0.330\std{0.253} \\
 & CEM (multi-step) & 0.241\std{0.077} & 0.469\std{0.213} & 0.199\std{0.131} & 0.271\std{0.232} \\
 & COMs & 0.351\std{0.069} & 0.511\std{0.240} & 0.375\std{0.157} & 0.348\std{0.221} \\
 & DiffPhyCon & 0.217\std{0.043} & 0.366\std{0.079} & 0.239\std{0.050} & 0.209\std{0.188} \\
 & CinDM & 0.187\std{0.025} & 0.263\std{0.226} & 0.229\std{0.142} & 0.177\std{0.207} \\
 & \textbf{GEM (Ours)} & \textbf{0.104\std{0.014}} & \textbf{0.173\std{0.120}} & \textbf{0.088\std{0.066}} & \textbf{0.357\std{0.171}} \\
\bottomrule
\end{tabular}}
\end{table}

%% file: sections/related_work.tex
\section{Related work}
\label{sec:related}
\textbf{Compositional Reasoning.} A large body of recent work has explored how multiple different instances of generative models can be compositionally combined for applications such as 2D image synthesis~\citep{du2020compositional,liu2021learning,lace,liu2022compositional,wu2022zeroc,du2023reduce,wang2023concept}, 3D synthesis~\citep{po2023compositional}, video synthesis~\citep{yang2023probabilistic}, trajectory planning~\citep{Du2019ModelBP,urain2021composable,gkanatsios2023energy,yang2023compositional}, multimodal perception~\citep{li2022pre} and hierarchical decision making~\citep{ajay2023compositional}. Technically, product of experts is an effective kind of approach to combine the predictive distributions of local experts \citep{hinton2002training,cohen2020healing,gordon2023identifiability,tautvaivsas2023heteroscedastic, wu2024compositional, zhang2025m2pde, oarga2025compositional, sun2026ecd, zhang2026cvp, bradley2025projective,wang2025eqm, soiffer2026catastrophic}. GEM extend the product of experts narrative by introducing explicit graph priors to parameterize the reusable knowledge, therefore enhancing generalization on modeling relations and concepts.

\textbf{Generative Inverse Design.} Inverse design plays a key role across science and engineering, including mechanical engineering \citep{coros2013computational}, materials science \citep{dijkstra2021predictive}, nanophotonics \citep{molesky2018inverse}, robotics \citep{saghafi2020optimal},  chemical engineering \citep{bhowmik2019perspective}, and aerospace engineering \citep{athanasopoulos2009parametric,anderson1999aerodynamic}. Classical methods rely on accurate but are inefficient solvers~\citep{rubinstein2004cross}. Deep learning-based design methods have made substantial progress. \citet{allen2022inverse, wu2022learning} introduced backpropagation through the dynamics with surrogate models. \citet{du2020functional} introduced an inverse method under different boundary conditions for Stokes systems. \citet{vandelden2025vibrations} introduced guided flow matching for structural vibration. Additionally, \citet{NABL, designbench, autoinverse, bidirectional, trabucco2021coms, wei2024diffphycon, wei2025cldiffphycon, hao20253did} demonstrated various deep learning-based methods in diverse inverse problems. Our work introduce a complex inverse design task supported by Taichi physics engine~\citep{hu2019difftaichi,hu2019taichi}, characterized by 3 structural generalization axis: topology, scale and constitution.

%% file: sections/conclusion.tex
\section{Conclusion}
\label{sec:conclusion}
In this work, we introduce Graph Energy Minimization to solve inverse problems, which is formulated as representing reusable knowledge from data structures.
We use energy functions to capture concepts manifested from smaller structures and then recombine these concepts to solve unseen complex problems at test time.
GEM exhibits remarkable performance through extensive experiments. More broadly speaking, we demonstrate a new learning paradigm: \textit{learn reusable knowledge on simple problems, compose it into new structures, and reason over those structures at inference time.}

%% file: sections/misc.tex
\textbf{Limitations.}
A limitation of our method is that it assumes a 
starting Gaussian distribution and models optimization 
as a sequence of Gaussian increments.
Future work could explore non-Gaussian objectives
and initializations that enable recurrent improvement
of initial solutions. Another limitation is that compositional generalization
does not necessarily preserve energy landscape fidelity
as the physical system grows.
Future work could explore multiscale energy representations
and hierarchical composition to better capture collective
physical interactions in large-scale systems.

\textbf{Disclosure of Generative AI Usage.}
We used large language models to assist with writing clarity, grammar, and experimental code development. All final wording, technical claims, code, results, figures’ scientific content, and conclusions were reviewed, validated, and produced by the authors.

\vspace{-10pt}
\section*{Data Availability \& Supplementary Information}
\href{https://github.com/AI4SciDisc/Graph_Energy_Minimization/blob/main/supplementary-information.pdf}{\textcolor{black}{\faFilePdf} Graph-Energy-Minimization/Supplementary-Information}\\
\vspace{-10pt}
{\href{https://huggingface.co/datasets/yuyao-mit/Graph-Energy-Minimization}{\hspace{-5.5pt}\includegraphics[height=13pt]{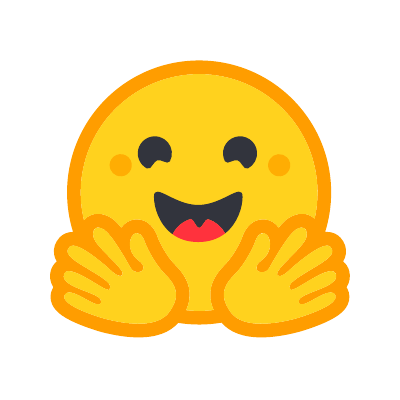}\ {Graph-Energy-Minimization/Dataset}}}

%% file: sections/appendix/appendix.tex
\input{sections/appendix/qualitative_examples}

%% file: sections/appendix/qualitative_examples.tex
\appendix
\part*{Appendices}
\label{app:qualitative_eg}

\begin{figure}[!h]
\centering
\includegraphics[width=\linewidth]{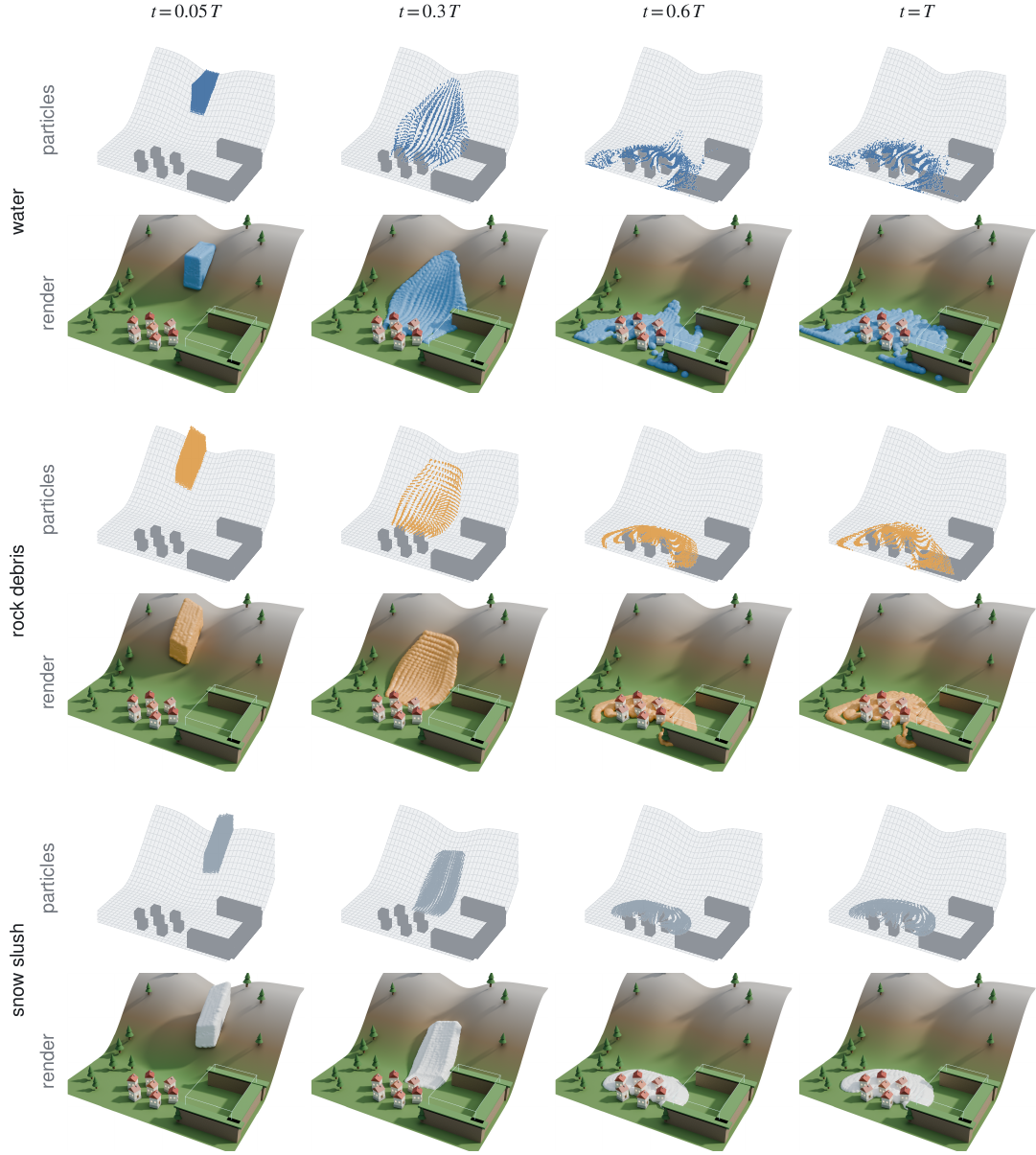}
\caption{\textbf{Qualitative demonstration of particle states and rendered dynamics.}}
\label{fig:ds-materials}
\end{figure}

%% file: main.bbl
\begin{thebibliography}{62}
\providecommand{\natexlab}[1]{#1}
\providecommand{\url}[1]{\texttt{#1}}
\expandafter\ifx\csname urlstyle\endcsname\relax
  \providecommand{\doi}[1]{doi: #1}\else
  \providecommand{\doi}{doi: \begingroup \urlstyle{rm}\Url}\fi

\bibitem[Ackerman and Thompson(2017)]{ackerman2017meta}
R.~Ackerman and V.~A. Thompson.
\newblock Meta-reasoning: Monitoring and control of thinking and reasoning.
\newblock \emph{Trends in cognitive sciences}, 21\penalty0 (8):\penalty0
  607--617, 2017.

\bibitem[Ajay et~al.(2023)Ajay, Han, Du, Li, Gupta, Jaakkola, Tenenbaum,
  Kaelbling, Srivastava, and Agrawal]{ajay2023compositional}
A.~Ajay, S.~Han, Y.~Du, S.~Li, A.~Gupta, T.~Jaakkola, J.~Tenenbaum,
  L.~Kaelbling, A.~Srivastava, and P.~Agrawal.
\newblock Compositional foundation models for hierarchical planning.
\newblock \emph{arXiv preprint arXiv:2309.08587}, 2023.

\bibitem[Allen et~al.(2022)Allen, Lopez-Guevara, Stachenfeld, Sanchez~Gonzalez,
  Battaglia, Hamrick, and Pfaff]{allen2022inverse}
K.~Allen, T.~Lopez-Guevara, K.~L. Stachenfeld, A.~Sanchez~Gonzalez,
  P.~Battaglia, J.~B. Hamrick, and T.~Pfaff.
\newblock Inverse design for fluid-structure interactions using graph network
  simulators.
\newblock In \emph{Advances in Neural Information Processing Systems},
  volume~35, pages 13759--13774. Curran Associates, Inc., 2022.

\bibitem[Anderson and Venkatakrishnan(1999)]{anderson1999aerodynamic}
W.~K. Anderson and V.~Venkatakrishnan.
\newblock Aerodynamic design optimization on unstructured grids with a
  continuous adjoint formulation.
\newblock \emph{Computers \& Fluids}, 28\penalty0 (4-5):\penalty0 443--480,
  1999.

\bibitem[Ansari et~al.(2022)Ansari, peter Seidel, Ferdowsi, and
  Babaei]{autoinverse}
N.~Ansari, H.~peter Seidel, N.~V. Ferdowsi, and V.~Babaei.
\newblock Autoinverse: Uncertainty aware inversion of neural networks.
\newblock In A.~H. Oh, A.~Agarwal, D.~Belgrave, and K.~Cho, editors,
  \emph{Advances in Neural Information Processing Systems}, 2022.
\newblock URL \url{https://openreview.net/forum?id=dNyCj1AbOb}.

\bibitem[Athanasopoulos et~al.(2009)Athanasopoulos, Ugail, and
  Castro]{athanasopoulos2009parametric}
M.~Athanasopoulos, H.~Ugail, and G.~G. Castro.
\newblock Parametric design of aircraft geometry using partial differential
  equations.
\newblock \emph{Advances in Engineering Software}, 40\penalty0 (7):\penalty0
  479--486, 2009.

\bibitem[Battaglia et~al.(2016)Battaglia, Pascanu, Lai, Rezende, and
  Kavukcuoglu]{battaglia2016interaction}
P.~W. Battaglia, R.~Pascanu, M.~Lai, D.~Rezende, and K.~Kavukcuoglu.
\newblock Interaction networks for learning about objects, relations and
  physics.
\newblock In \emph{Advances in Neural Information Processing Systems
  (NeurIPS)}, 2016.

\bibitem[Bhowmik et~al.(2019)Bhowmik, Castelli, Garcia-Lastra, J{\o}rgensen,
  Winther, and Vegge]{bhowmik2019perspective}
A.~Bhowmik, I.~E. Castelli, J.~M. Garcia-Lastra, P.~B. J{\o}rgensen,
  O.~Winther, and T.~Vegge.
\newblock A perspective on inverse design of battery interphases using
  multi-scale modelling, experiments and generative deep learning.
\newblock \emph{Energy Storage Materials}, 21:\penalty0 446--456, 2019.

\bibitem[Bradley et~al.(2025)Bradley, Nakkiran, Berthelot, Thornton, and
  Susskind]{bradley2025projective}
A.~Bradley, P.~Nakkiran, D.~Berthelot, J.~Thornton, and J.~M. Susskind.
\newblock Mechanisms of projective composition of diffusion models.
\newblock In \emph{International Conference on Machine Learning}, 2025.

\bibitem[Brandstetter et~al.(2022)Brandstetter, Worrall, and
  Welling]{brandstetter2022message}
J.~Brandstetter, D.~E. Worrall, and M.~Welling.
\newblock Message passing neural {PDE} solvers.
\newblock In \emph{International Conference on Learning Representations}, 2022.
\newblock URL \url{https://openreview.net/forum?id=vSix3HPYKSU}.

\bibitem[Chen et~al.(2023)Chen, Zhang, Liu, and Coates]{bidirectional}
C.~Chen, Y.~Zhang, X.~Liu, and M.~Coates.
\newblock Bidirectional learning for offline model-based biological sequence
  design, 2023.
\newblock URL \url{https://openreview.net/forum?id=luEG3j9LW5-}.

\bibitem[Cohen et~al.(2020)Cohen, Mbuvha, Marwala, and
  Deisenroth]{cohen2020healing}
S.~Cohen, R.~Mbuvha, T.~Marwala, and M.~Deisenroth.
\newblock Healing products of gaussian process experts.
\newblock In \emph{International Conference on Machine Learning}, pages
  2068--2077. PMLR, 2020.

\bibitem[Coros et~al.(2013)Coros, Thomaszewski, Noris, Sueda, Forberg, Sumner,
  Matusik, and Bickel]{coros2013computational}
S.~Coros, B.~Thomaszewski, G.~Noris, S.~Sueda, M.~Forberg, R.~W. Sumner,
  W.~Matusik, and B.~Bickel.
\newblock Computational design of mechanical characters.
\newblock \emph{ACM Transactions on Graphics (TOG)}, 32\penalty0 (4):\penalty0
  1--12, 2013.

\bibitem[Dijkstra and Luijten(2021)]{dijkstra2021predictive}
M.~Dijkstra and E.~Luijten.
\newblock From predictive modelling to machine learning and reverse engineering
  of colloidal self-assembly.
\newblock \emph{Nature materials}, 20\penalty0 (6):\penalty0 762--773, 2021.

\bibitem[Du et~al.(2020{\natexlab{a}})Du, Wu, Spielberg, Matusik, Zhu, and
  Sifakis]{du2020functional}
T.~Du, K.~Wu, A.~Spielberg, W.~Matusik, B.~Zhu, and E.~Sifakis.
\newblock Functional optimization of fluidic devices with differentiable stokes
  flow.
\newblock \emph{ACM Transactions on Graphics (TOG)}, 39\penalty0 (6):\penalty0
  1--15, 2020{\natexlab{a}}.

\bibitem[Du et~al.(2019)Du, Lin, and Mordatch]{Du2019ModelBP}
Y.~Du, T.~Lin, and I.~Mordatch.
\newblock Model based planning with energy based models.
\newblock \emph{CORL}, 2019.

\bibitem[Du et~al.(2020{\natexlab{b}})Du, Li, and
  Mordatch]{du2020compositional}
Y.~Du, S.~Li, and I.~Mordatch.
\newblock Compositional visual generation with energy based models.
\newblock In \emph{Advances in Neural Information Processing Systems},
  2020{\natexlab{b}}.

\bibitem[Du et~al.(2023)Du, Durkan, Strudel, Tenenbaum, Dieleman, Fergus,
  Sohl-Dickstein, Doucet, and Grathwohl]{du2023reduce}
Y.~Du, C.~Durkan, R.~Strudel, J.~B. Tenenbaum, S.~Dieleman, R.~Fergus,
  J.~Sohl-Dickstein, A.~Doucet, and W.~Grathwohl.
\newblock Reduce, reuse, recycle: Compositional generation with energy-based
  diffusion models and mcmc.
\newblock \emph{arXiv preprint arXiv:2302.11552}, 2023.

\bibitem[Du et~al.(2024)Du, Durkan, Strudel, Tenenbaum, Dieleman, Fergus,
  Sohl-Dickstein, Doucet, and Grathwohl]{du2024reducereuserecyclecompositional}
Y.~Du, C.~Durkan, R.~Strudel, J.~B. Tenenbaum, S.~Dieleman, R.~Fergus,
  J.~Sohl-Dickstein, A.~Doucet, and W.~Grathwohl.
\newblock Reduce, reuse, recycle: Compositional generation with energy-based
  diffusion models and mcmc, 2024.
\newblock URL \url{https://arxiv.org/abs/2302.11552}.

\bibitem[Gkanatsios et~al.(2023)Gkanatsios, Jain, Xian, Zhang, Atkeson, and
  Fragkiadaki]{gkanatsios2023energy}
N.~Gkanatsios, A.~Jain, Z.~Xian, Y.~Zhang, C.~Atkeson, and K.~Fragkiadaki.
\newblock Energy-based models as zero-shot planners for compositional scene
  rearrangement.
\newblock \emph{arXiv preprint arXiv:2304.14391}, 2023.

\bibitem[Gordon et~al.(2023)Gordon, Kant, Ma, Schulman, and
  Staicu]{gordon2023identifiability}
S.~L. Gordon, M.~Kant, E.~Ma, L.~J. Schulman, and A.~Staicu.
\newblock Identifiability of product of experts models.
\newblock \emph{arXiv preprint arXiv:2310.09397}, 2023.

\bibitem[Hao et~al.(2025)Hao, Zhu, and Yang]{hao20253did}
Y.~Hao, L.~Zhu, and Y.~Yang.
\newblock {3DID}: Direct {3D} inverse design for aerodynamics with
  physics-aware optimization.
\newblock In \emph{Advances in Neural Information Processing Systems}, 2025.

\bibitem[Hinton(2002)]{hinton2002training}
G.~E. Hinton.
\newblock Training products of experts by minimizing contrastive divergence.
\newblock \emph{Neural computation}, 14\penalty0 (8):\penalty0 1771--1800,
  2002.

\bibitem[Hu et~al.(2018)Hu, Fang, Ge, Qu, Zhu, Pradhana, and
  Jiang]{hu2018mlsmpm}
Y.~Hu, Y.~Fang, Z.~Ge, Z.~Qu, Y.~Zhu, A.~Pradhana, and C.~Jiang.
\newblock A moving least squares material point method with displacement
  discontinuity and two-way rigid body coupling.
\newblock \emph{ACM Transactions on Graphics}, 37\penalty0 (4):\penalty0
  150:1--150:14, 2018.

\bibitem[Hu et~al.(2019)Hu, Li, Anderson, Ragan-Kelley, and
  Durand]{hu2019taichi}
Y.~Hu, T.-M. Li, L.~Anderson, J.~Ragan-Kelley, and F.~Durand.
\newblock Taichi: A language for high-performance computation on spatially
  sparse data structures.
\newblock \emph{ACM Transactions on Graphics}, 38\penalty0 (6):\penalty0
  201:1--201:16, 2019.

\bibitem[Hu et~al.(2020)Hu, Anderson, Li, Sun, Carr, Ragan-Kelley, and
  Durand]{hu2019difftaichi}
Y.~Hu, L.~Anderson, T.-M. Li, Q.~Sun, N.~Carr, J.~Ragan-Kelley, and F.~Durand.
\newblock Difftaichi: Differentiable programming for physical simulation.
\newblock \emph{ICLR}, 2020.

\bibitem[Jing et~al.(2022)Jing, Wang, Wu, Ren, Xie, Liu, Ye, Li, Fan, and
  Chen]{jing2022neural}
G.~Jing, P.~Wang, H.~Wu, J.~Ren, Z.~Xie, J.~Liu, H.~Ye, Y.~Li, D.~Fan, and
  S.~Chen.
\newblock Neural network-based surrogate model for inverse design of
  metasurfaces.
\newblock \emph{Photonics Research}, 10\penalty0 (6):\penalty0 1462--1471,
  2022.
\newblock \doi{10.1364/PRJ.450564}.

\bibitem[Kahneman(2011)]{kahneman2011thinking}
D.~Kahneman.
\newblock \emph{Thinking, fast and slow}.
\newblock macmillan, 2011.

\bibitem[Kipf et~al.(2018)Kipf, Fetaya, Wang, Welling, and
  Zemel]{kipf2018neural}
T.~Kipf, E.~Fetaya, K.-C. Wang, M.~Welling, and R.~Zemel.
\newblock Neural relational inference for interacting systems.
\newblock In \emph{International Conference on Machine Learning (ICML)}, 2018.

\bibitem[Li et~al.(2022)Li, Puig, Paxton, Du, Wang, Fan, Chen, Huang,
  Aky{\"u}rek, Anandkumar, et~al.]{li2022pre}
S.~Li, X.~Puig, C.~Paxton, Y.~Du, C.~Wang, L.~Fan, T.~Chen, D.-A. Huang,
  E.~Aky{\"u}rek, A.~Anandkumar, et~al.
\newblock Pre-trained language models for interactive decision-making.
\newblock \emph{Advances in Neural Information Processing Systems},
  35:\penalty0 31199--31212, 2022.

\bibitem[Li et~al.(2019)Li, Wu, Tedrake, Tenenbaum, and
  Torralba]{li2019learning}
Y.~Li, J.~Wu, R.~Tedrake, J.~B. Tenenbaum, and A.~Torralba.
\newblock Learning particle dynamics for manipulating rigid bodies, deformable
  objects, and fluids.
\newblock In \emph{International Conference on Learning Representations
  (ICLR)}, 2019.

\bibitem[Liu et~al.(2021)Liu, Li, Du, Tenenbaum, and Torralba]{liu2021learning}
N.~Liu, S.~Li, Y.~Du, J.~Tenenbaum, and A.~Torralba.
\newblock Learning to compose visual relations.
\newblock \emph{Advances in Neural Information Processing Systems},
  34:\penalty0 23166--23178, 2021.

\bibitem[Liu et~al.(2022)Liu, Li, Du, Torralba, and
  Tenenbaum]{liu2022compositional}
N.~Liu, S.~Li, Y.~Du, A.~Torralba, and J.~B. Tenenbaum.
\newblock Compositional visual generation with composable diffusion models.
\newblock \emph{arXiv preprint arXiv:2206.01714}, 2022.

\bibitem[Lu et~al.(2021)Lu, Pestourie, Yao, Wang, Verdugo, and
  Johnson]{lu2021physics}
L.~Lu, R.~Pestourie, W.~Yao, Z.~Wang, F.~Verdugo, and S.~G. Johnson.
\newblock Physics-informed neural networks with hard constraints for inverse
  design.
\newblock \emph{SIAM Journal on Scientific Computing}, 43\penalty0
  (6):\penalty0 B1105--B1132, 2021.
\newblock \doi{10.1137/21M1397908}.

\bibitem[Molesky et~al.(2018)Molesky, Lin, Piggott, Jin, Vuckovi{\'c}, and
  Rodriguez]{molesky2018inverse}
S.~Molesky, Z.~Lin, A.~Y. Piggott, W.~Jin, J.~Vuckovi{\'c}, and A.~W.
  Rodriguez.
\newblock Inverse design in nanophotonics.
\newblock \emph{Nature Photonics}, 12\penalty0 (11):\penalty0 659--670, 2018.

\bibitem[Nie et~al.(2021)Nie, Vahdat, and Anandkumar]{lace}
W.~Nie, A.~Vahdat, and A.~Anandkumar.
\newblock Controllable and compositional generation with latent-space
  energy-based models.
\newblock \emph{Advances in Neural Information Processing Systems}, 34, 2021.

\bibitem[Oarga and Du(2025)]{oarga2025compositional}
A.~Oarga and Y.~Du.
\newblock Generalizable reasoning through compositional energy minimization.
\newblock In \emph{Advances in Neural Information Processing Systems}, 2025.

\bibitem[Po and Wetzstein(2023)]{po2023compositional}
R.~Po and G.~Wetzstein.
\newblock Compositional 3d scene generation using locally conditioned
  diffusion.
\newblock \emph{arXiv preprint arXiv:2303.12218}, 2023.

\bibitem[Pourkamali-Anaraki et~al.(2024)Pourkamali-Anaraki, Husseini, Pineda,
  Bednarcyk, and Stapleton]{pourkamali2024twostage}
F.~Pourkamali-Anaraki, J.~F. Husseini, E.~J. Pineda, B.~A. Bednarcyk, and S.~E.
  Stapleton.
\newblock Two-stage surrogate modeling for data-driven design optimization with
  application to composite microstructure generation.
\newblock \emph{arXiv preprint arXiv:2401.02008}, 2024.

\bibitem[Ren et~al.(2020)Ren, Padilla, and Malof]{NABL}
S.~Ren, W.~Padilla, and J.~Malof.
\newblock Benchmarking deep inverse models over time, and the neural-adjoint
  method.
\newblock In H.~Larochelle, M.~Ranzato, R.~Hadsell, M.~Balcan, and H.~Lin,
  editors, \emph{Advances in Neural Information Processing Systems}, volume~33,
  pages 38--48. Curran Associates, Inc., 2020.
\newblock URL
  \url{https://proceedings.neurips.cc/paper_files/paper/2020/file/007ff380ee5ac49ffc34442f5c2a2b86-Paper.pdf}.

\bibitem[Rubinstein and Kroese(2004)]{rubinstein2004cross}
R.~Y. Rubinstein and D.~P. Kroese.
\newblock \emph{The cross-entropy method: a unified approach to combinatorial
  optimization, Monte-Carlo simulation, and machine learning}, volume 133.
\newblock Springer, 2004.

\bibitem[Saghafi and Lavimi(2020)]{saghafi2020optimal}
M.~Saghafi and R.~Lavimi.
\newblock Optimal design of nose and tail of an autonomous underwater vehicle
  hull to reduce drag force using numerical simulation.
\newblock \emph{Proceedings of the Institution of Mechanical Engineers, Part M:
  Journal of Engineering for the Maritime Environment}, 234\penalty0
  (1):\penalty0 76--88, 2020.

\bibitem[Sanchez-Gonzalez et~al.(2020)Sanchez-Gonzalez, Godwin, Pfaff, Ying,
  Leskovec, and Battaglia]{sanchez2020learning}
A.~Sanchez-Gonzalez, J.~Godwin, T.~Pfaff, R.~Ying, J.~Leskovec, and
  P.~Battaglia.
\newblock Learning to simulate complex physics with graph networks.
\newblock In \emph{International Conference on Machine Learning}, pages
  8459--8468. PMLR, 2020.

\bibitem[Soiffer et~al.(2026)Soiffer, Squires, Guan, Hartford, and
  Ravikumar]{soiffer2026catastrophic}
D.~Soiffer, C.~Squires, Y.~Guan, J.~Hartford, and P.~Ravikumar.
\newblock Catastrophic compositional generation: Why vanilla diffusion models
  fail to extrapolate.
\newblock \emph{arXiv preprint arXiv:2606.23920}, 2026.

\bibitem[Sun et~al.(2026)Sun, Mishra, Lu, Xu, and Armeni]{sun2026ecd}
T.~Sun, U.~A. Mishra, J.~Lu, D.~Xu, and I.~Armeni.
\newblock Energy-based compositional diffusion planning.
\newblock In \emph{International Conference on Machine Learning}, 2026.

\bibitem[Tautvai{\v{s}}as and
  {\v{Z}}ilinskas(2023)]{tautvaivsas2023heteroscedastic}
S.~Tautvai{\v{s}}as and J.~{\v{Z}}ilinskas.
\newblock Heteroscedastic bayesian optimization using generalized product of
  experts.
\newblock \emph{Journal of Global Optimization}, pages 1--21, 2023.

\bibitem[Trabucco et~al.(2021{\natexlab{a}})Trabucco, Kumar, Geng, and
  Levine]{designbench}
B.~Trabucco, A.~Kumar, X.~Geng, and S.~Levine.
\newblock Design-bench: Benchmarks for data-driven offline model-based
  optimization, 2021{\natexlab{a}}.
\newblock URL \url{https://openreview.net/forum?id=cQzf26aA3vM}.

\bibitem[Trabucco et~al.(2021{\natexlab{b}})Trabucco, Kumar, Geng, and
  Levine]{trabucco2021coms}
B.~Trabucco, A.~Kumar, X.~Geng, and S.~Levine.
\newblock Conservative objective models for effective offline model-based
  optimization.
\newblock In \emph{International Conference on Machine Learning (ICML)},
  2021{\natexlab{b}}.

\bibitem[Urain et~al.(2021)Urain, Li, Liu, D'Eramo, and
  Peters]{urain2021composable}
J.~Urain, A.~Li, P.~Liu, C.~D'Eramo, and J.~Peters.
\newblock Composable energy policies for reactive motion generation and
  reinforcement learning.
\newblock \emph{arXiv preprint arXiv:2105.04962}, 2021.

\bibitem[van Delden et~al.(2025)van Delden, Schultz, Rothe, Libner, Langer, and
  L{\"u}ddecke]{vandelden2025vibrations}
J.~van Delden, J.~Schultz, S.~Rothe, C.~Libner, S.~C. Langer, and
  T.~L{\"u}ddecke.
\newblock Minimizing structural vibrations via guided flow matching design
  optimization.
\newblock \emph{arXiv preprint arXiv:2506.15263}, 2025.

\bibitem[Wang and Du(2025)]{wang2025eqm}
R.~Wang and Y.~Du.
\newblock Equilibrium matching: Generative modeling with implicit energy-based
  models.
\newblock \emph{arXiv preprint arXiv:2510.02300}, 2025.

\bibitem[Wang et~al.(2023)Wang, Gui, Negrea, and Veitch]{wang2023concept}
Z.~Wang, L.~Gui, J.~Negrea, and V.~Veitch.
\newblock Concept algebra for text-controlled vision models.
\newblock \emph{arXiv preprint arXiv:2302.03693}, 2023.

\bibitem[Wei et~al.(2024)Wei, Hu, Feng, Feng, Du, Zhang, Wang, Wang, Ma, and
  Wu]{wei2024diffphycon}
L.~Wei, P.~Hu, R.~Feng, H.~Feng, Y.~Du, T.~Zhang, R.~Wang, Y.~Wang, Z.-M. Ma,
  and T.~Wu.
\newblock {DiffPhyCon}: A generative approach to control complex physical
  systems.
\newblock In \emph{Advances in Neural Information Processing Systems
  (NeurIPS)}, 2024.

\bibitem[Wei et~al.(2025)Wei, Feng, Yang, Feng, Hu, Zheng, Zhang, Fan, and
  Wu]{wei2025cldiffphycon}
L.~Wei, H.~Feng, Y.~Yang, R.~Feng, P.~Hu, X.~Zheng, T.~Zhang, D.~Fan, and
  T.~Wu.
\newblock {CL-DiffPhyCon}: Closed-loop diffusion control of complex physical
  systems.
\newblock In \emph{International Conference on Learning Representations}, 2025.

\bibitem[Wu et~al.(2022{\natexlab{a}})Wu, Maruyama, and
  Leskovec]{wu2022learning}
T.~Wu, T.~Maruyama, and J.~Leskovec.
\newblock Learning to accelerate partial differential equations via latent
  global evolution.
\newblock \emph{Advances in Neural Information Processing Systems},
  35:\penalty0 2240--2253, 2022{\natexlab{a}}.

\bibitem[Wu et~al.(2022{\natexlab{b}})Wu, Tjandrasuwita, Wu, Yang, Liu, Sosic,
  and Leskovec]{wu2022zeroc}
T.~Wu, M.~Tjandrasuwita, Z.~Wu, X.~Yang, K.~Liu, R.~Sosic, and J.~Leskovec.
\newblock Zeroc: A neuro-symbolic model for zero-shot concept recognition and
  acquisition at inference time.
\newblock \emph{Advances in Neural Information Processing Systems},
  35:\penalty0 9828--9840, 2022{\natexlab{b}}.

\bibitem[Wu et~al.(2024)Wu, Maruyama, Wei, Zhang, Du, Iaccarino, and
  Leskovec]{wu2024compositional}
T.~Wu, T.~Maruyama, L.~Wei, T.~Zhang, Y.~Du, G.~Iaccarino, and J.~Leskovec.
\newblock Compositional generative inverse design.
\newblock In \emph{The Twelfth International Conference on Learning
  Representations}, 2024.
\newblock URL \url{https://openreview.net/forum?id=wmX0CqFSd7}.

\bibitem[Yang et~al.(2023{\natexlab{a}})Yang, Du, Dai, Schuurmans, Tenenbaum,
  and Abbeel]{yang2023probabilistic}
M.~Yang, Y.~Du, B.~Dai, D.~Schuurmans, J.~B. Tenenbaum, and P.~Abbeel.
\newblock Probabilistic adaptation of text-to-video models.
\newblock \emph{arXiv preprint arXiv:2306.01872}, 2023{\natexlab{a}}.

\bibitem[Yang et~al.(2023{\natexlab{b}})Yang, Mao, Du, Wu, Tenenbaum,
  Lozano-P{\'e}rez, and Kaelbling]{yang2023compositional}
Z.~Yang, J.~Mao, Y.~Du, J.~Wu, J.~B. Tenenbaum, T.~Lozano-P{\'e}rez, and L.~P.
  Kaelbling.
\newblock Compositional diffusion-based continuous constraint solvers.
\newblock \emph{arXiv preprint arXiv:2309.00966}, 2023{\natexlab{b}}.

\bibitem[Zhang et~al.(2025)Zhang, Liu, Qi, Jiao, and Wu]{zhang2025m2pde}
T.~Zhang, Z.~Liu, F.~Qi, Y.~Jiao, and T.~Wu.
\newblock {M2PDE}: Compositional generative multiphysics and multi-component
  {PDE} simulation.
\newblock In \emph{International Conference on Machine Learning}, 2025.

\bibitem[Zhang et~al.(2026)Zhang, Luo, Mishra, Shin, Chen, and
  Xu]{zhang2026cvp}
Y.~Zhang, Y.~Luo, U.~A. Mishra, W.~C. Shin, Y.~Chen, and D.~Xu.
\newblock Compositional visual planning via inference-time diffusion scaling.
\newblock In \emph{International Conference on Learning Representations}, 2026.

\bibitem[Zhao et~al.(2022)Zhao, Lindell, and Wetzstein]{qzhao2022graphpde}
Q.~Zhao, D.~B. Lindell, and G.~Wetzstein.
\newblock Learning to solve {P}{D}{E}-constrained inverse problems with graph
  networks.
\newblock In \emph{ICML}, 2022.

\end{thebibliography}
